\documentclass{article}

\makeatletter
\ifdefined\pdfsuppressptexinfo\pdfsuppressptexinfo=15\fi
\ifdefined\pdfinfoomitdate\pdfinfoomitdate=1\fi

\usepackage{etoolbox}
\usepackage{sourcesanspro}
\usepackage[margin=1in]{geometry}
\usepackage{placeins}
\usepackage{setspace}

\usepackage{graphicx}
\usepackage[hyperfootnotes=false]{hyperref}
\usepackage{booktabs}
\usepackage{amsfonts}
\usepackage{microtype}
\usepackage{xcolor}
\usepackage{tcolorbox}
\tcbuselibrary{skins}

\newcommand\headingfont[1]{{\sffamily\bfseries #1 }}

\definecolor{youtuBlue}{RGB}{0, 82, 217}
\definecolor{youtuLightBlue}{RGB}{235, 245, 255}
\definecolor{youtuText}{HTML}{1C2B33}

\hypersetup{
    colorlinks=true,
    linkcolor=youtuBlue,
    citecolor=youtuBlue,
    urlcolor=youtuBlue,
    pdfauthor={Youtu-VL-GUI Team},
    pdftitle={Youtu-VL-GUI: A Compact GUI-Only Agent Toward High-Performance Computer Use},
}

\renewcommand{\title}[1]{\newcommand{\titlelist}{\begin{center}{\LARGE\bf #1}\end{center}}}

\renewcommand\addtolist[5][]{
  \begingroup
    \if\relax#3\relax\def\sep{}\else\def\sep{#5}\fi
    \let\protect\@unexpandable@protect
    \xdef#3{\expandafter{#3}\sep #4[#1]{#2}}\endgroup
}

\newcommand\authorlist{}
\newcommand\authorformat[2][]{\begin{center}{{\headingfont{#2$^{#1}$}}}\end{center}}
\renewcommand\author[2][]{\addtolist[#1]{#2}{\authorlist}{\authorformat}{, }}

\newcommand\metadatalist{}
\newcommand\metadataformat[2][]{{\small \makebox[7.6em][l]{\bfseries #1:}#2}}
\newcommand\metadata[2][]{\addtolist[#1]{#2}{\metadatalist}{\metadataformat}{\par}}

\newcommand\sourcecode[1]{\metadata[\raisebox{-0.1em}{\includegraphics[height=1em]{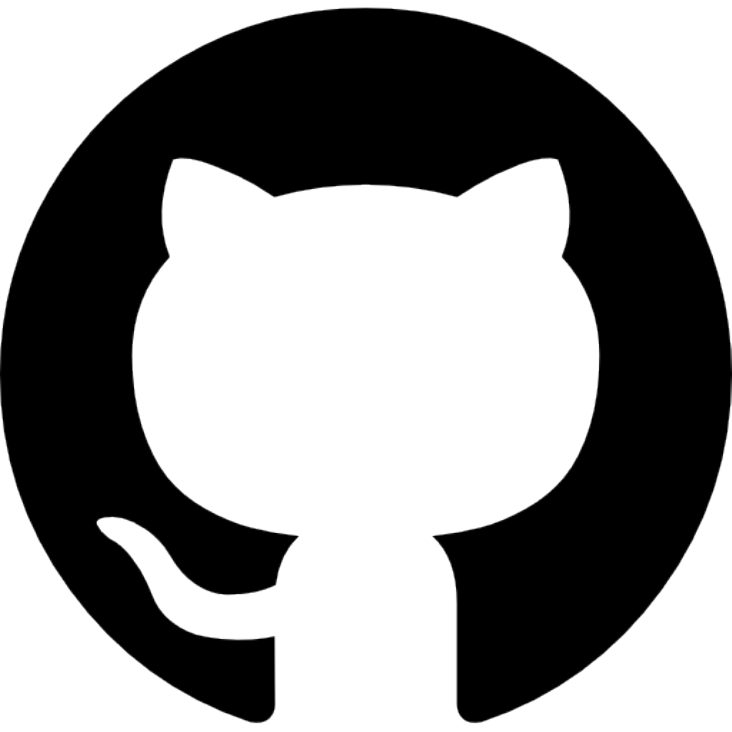}} Code]{\url{#1}}}
\newcommand\project[1]{\metadata[{\raisebox{-0.1em}{\includegraphics[height=1em]{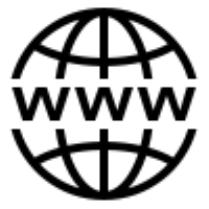}}} Project Page]{\url{#1}}}

\renewcommand{\abstract}[1]{\newcommand{\abstractlist}{{\color{youtuText} #1}}}

\newcommand{\mymaketitle}{\setlength{\parindent}{0cm}
  \setlength{\parskip}{0.5cm}
  {
    \setlength{\parskip}{0cm}
    \raggedright
    {
      \setstretch{1.618}
      \titlelist\par
    }
    \vskip 0.2cm
    \authorlist\par
    \vskip 0.2cm
  }
  \begin{tcolorbox}[colback=youtuLightBlue, left=0.30cm, right=0.30cm, top=0.35cm, bottom=0.35cm, arc=10pt, enhanced, frame hidden, before skip=0pt, grow to left by=1.5pt, grow to right by=1.5pt]
    \abstractlist\par
    \vskip 0.25cm
    \ifdefempty{\metadatalist}{}{\metadatalist\par}
  \end{tcolorbox}
  \FloatBarrier
}

\renewcommand{\maketitle}{\mymaketitle}
\renewcommand{\section}{\@startsection{section}{1}{\z@}{-3.5ex \@plus -1ex \@minus -.2ex}{2.3ex \@plus.2ex}{\normalfont\Large\bfseries\color{youtuBlue}\headingfont}}
\renewcommand{\subsection}{\@startsection{subsection}{2}{\z@}{-3.25ex\@plus -1ex \@minus -.2ex}{1.5ex \@plus .2ex}{\normalfont\large\bfseries\color{youtuBlue}\headingfont}}
\renewcommand{\subsubsection}{\@startsection{subsubsection}{3}{\z@}{-3.25ex\@plus -1ex \@minus -.2ex}{1.5ex \@plus .2ex}{\normalfont\normalsize\bfseries\color{youtuBlue}\headingfont}}

\usepackage[font={small}]{caption}
\usepackage{fancyhdr}
\makeatother

\usepackage{mathpazo}
\usepackage[numbers]{natbib}
\usepackage{xurl}

\usepackage{textcomp}
\usepackage{xspace}

\usepackage{multirow}
\usepackage{float}

\usepackage{amsmath}
\usepackage{amssymb}

\usepackage{colortbl}

\newcommand{\hfilll}{\hspace{0pt plus 1filll}}

\usepackage[T1]{fontenc}
\usepackage[scale=0.9]{sourcecodepro}
\newcommand{\figfont}{\fontfamily{ptm}\selectfont}
\definecolor{figMuted}{HTML}{4F6478}
\definecolor{figCool}{HTML}{EFF5FB}
\colorlet{figBlue}{youtuBlue}
\newcommand{\reportTableStyle}{\normalsize
  \setlength{\tabcolsep}{1pt}\setlength{\aboverulesep}{1.7pt}\setlength{\belowrulesep}{1.7pt}\renewcommand{\arraystretch}{0.97}}
\newcommand{\reportHead}[1]{{\small\figfont\bfseries #1}}
\newcommand{\scoreHead}[1]{\multirow{2}{*}{\reportHead{\shortstack{#1}}}}
\newcommand{\scoreGroup}[2]{\rowcolor{figCool}[0pt][0pt]
  \multicolumn{#1}{@{}l@{}}{\hspace{3pt}\small\bfseries\color{figMuted}#2}\\}
\newcommand{\evalUnknown}{\textcolor{figMuted}{Unknown}}
\newcommand{\evalMoE}[2]{\makebox[2.08em][r]{#1}\,/\,\makebox[2.08em][l]{#2}}
\newcommand{\scoreTableStyle}{\reportTableStyle
  \renewcommand{\evalSelfMark}{\rlap{\textsuperscript{*}}}\renewcommand{\evalTwo}{\rlap{\textsuperscript{\ensuremath{\dagger}}}}\renewcommand{\evalHybrid}{\rlap{\textsuperscript{\normalfont H}}}}
\newcommand{\evalGuiMacAgentBench}{75.0}
\newcommand{\evalGuiWindowsAgentArena}{67.5}
\newcommand{\evalGuiOSWorldVerified}{83.1}
\newcommand{\evalGuiMacArena}{89.6}
\newcommand{\evalGuiOSWorldTwoOne}{56.1}
\newcommand{\evalGuiOSWorldTwoOneWithCLI}{62.8}
\newcommand{\evalGuiCADWorld}{11.0}
\newcommand{\evalGuiOfficeBench}{68.7}
\newcommand{\evalGuiWordEval}{71.3}

\makeatletter

\def\OurMethod{Youtu-VL-GUI\xspace}
\def\OurMethodBF{\textbf{Youtu-VL-GUI}\xspace}

\def\OurTitle{\OurMethod: A Compact GUI-Only Agent Toward High-Performance Computer Use}

\makeatother

\makeatletter
\renewcommand{\paragraph}{\@startsection{paragraph}{4}{\z@}{0.2ex \@plus .2ex}{-1em}{\normalfont\normalsize\bfseries}}
\makeatother

\newcommand{\evalDash}{\textcolor{figMuted}{\textendash}}
\newcommand{\evalSelfMark}{\textsuperscript{*}}
\newcommand{\evalSelf}[2][]{\mbox{#1{#2}\evalSelfMark}}
\newcommand{\evalRep}[2][]{\mbox{#1{#2}}}
\newcommand{\evalTwo}{\textsuperscript{\ensuremath{\dagger}}}

\newcommand{\evalHybrid}{\textsuperscript{\normalfont H}}

\usepackage{flafter}

\title{\raisebox{-0.32\height}{\includegraphics[height=1.75em]{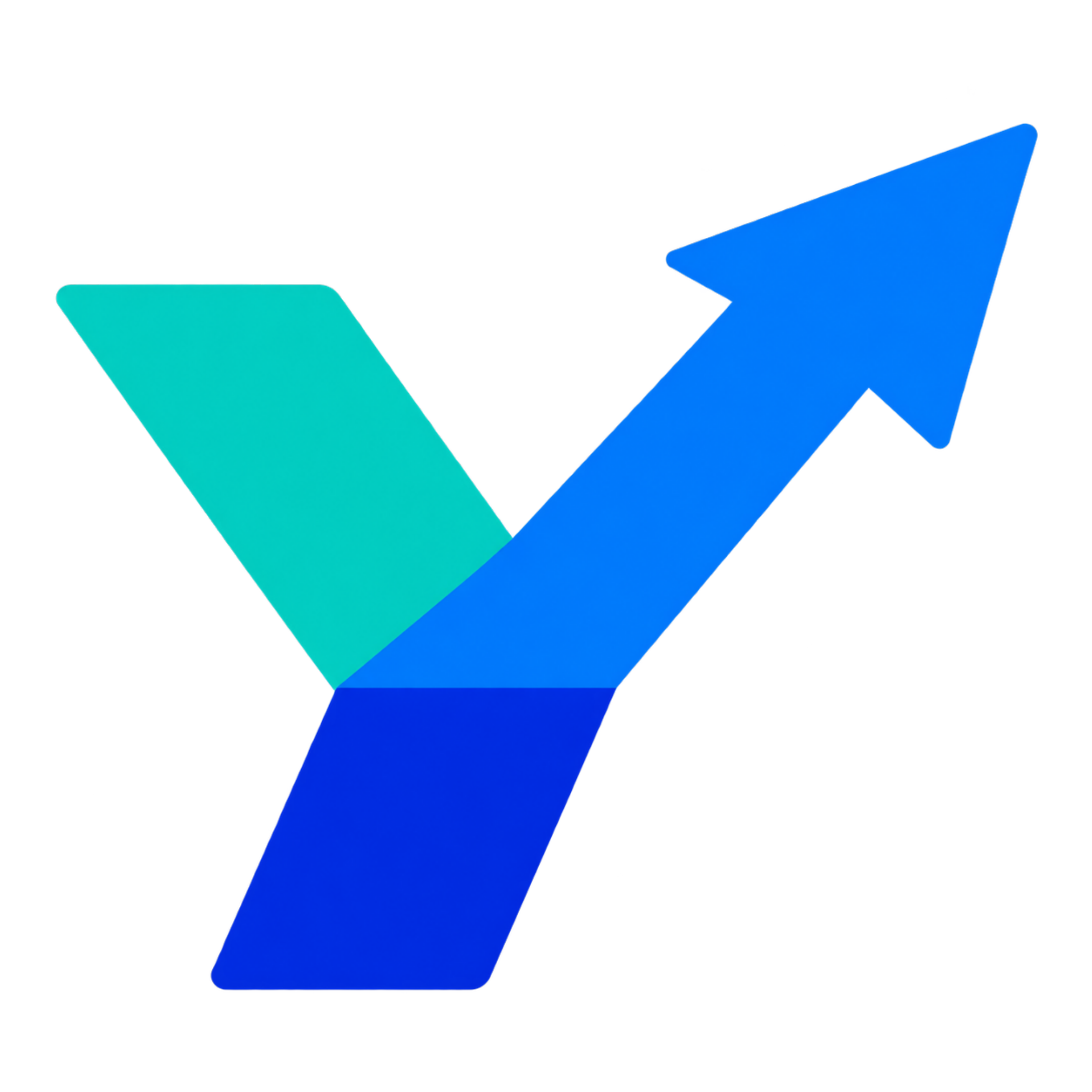}}\hspace{0.3em}\OurTitle}
\author{\OurMethod Team$^*$}

\project{https://tencentcloudadp.github.io/youtu-vl/}
\sourcecode{https://github.com/TencentCloudADP/youtu-vl}

\begin{document}

\abstract{

We present \OurMethod, an open GUI-only computer-use agent that uses a compact model and controls macOS, Windows, and Ubuntu through screenshots, a mouse, and a keyboard alone.
Large language models are increasingly asked not only to answer questions but to operate computers, and existing efforts follow two routes: CLI-oriented agents act through shells, scripts, and command-line tools, whereas GUI-oriented agents perceive the screen and act with a mouse and keyboard.
We pursue the GUI route because it requires nothing beyond the interface software already offers to humans, while placing the agent on a shared screen that the user can watch, interrupt, and correct.
Open models, however, still trail closed systems under GUI-only control, and their strongest published results often rely on shells or application APIs, which leaves open how far the screen alone can take an open model.
We build tasks whose outcome a program can check, and apply supervised fine-tuning to selected turns of verified demonstrations, progressing from short to long contexts.
We then merge the fine-tuned and base models to recover general capabilities while retaining GUI skills.
Starting from the merged policy, we train on live desktops with reinforcement learning and use prefix trees to assign credit to individual turns.
One harness drives data collection, training, and evaluation through the same interaction loop.
Under GUI-only evaluation, \OurMethod delivers competitive performance across all three desktop platforms while activating a small fraction of the parameters used by the strongest open-source agents.
On macOS, it leads the open-source models in our comparison with scores of \evalGuiMacAgentBench{}\% on MacAgentBench and \evalGuiMacArena{}\% on MacArena.
On Ubuntu, it records a GUI-only score of \evalGuiOSWorldTwoOne{}\% on the long-horizon workflows of OSWorld~2.1, and on Windows it reaches \evalGuiWindowsAgentArena{}\% on Windows Agent Arena, remaining competitive with open-source models an order of magnitude larger.
We will release the code and models to support further research on GUI-only computer use.

}
\maketitle

\renewcommand{\thefootnote}{*}
\footnotetext{Author list and contributions are given at the end of the main text.}
\renewcommand{\thefootnote}{\arabic{footnote}}

\begin{figure}[H]
\centering
\includegraphics[width=\textwidth]{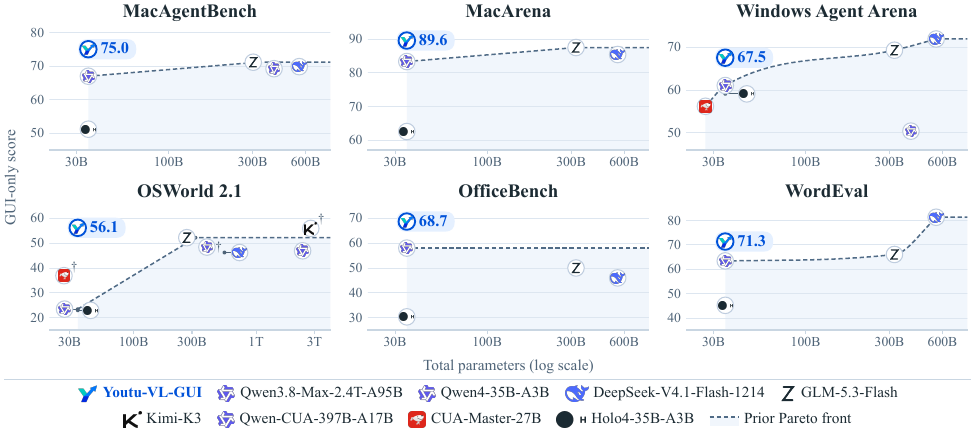}
\caption{\textbf{GUI-only score versus total parameters on computer-use benchmarks.}
The dashed curve traces the Pareto frontier of the open-source baselines.
OSWorld~2.0 scores (†) do not count toward the OSWorld~2.1 frontier.
}
\label{fig:teaser}
\end{figure}

\vspace{-0.3cm}

\section{Introduction}
\label{sec:introduction}

Large language models (LLMs) are increasingly asked not only to answer questions but also to operate computers on a user's behalf.
We call systems that do the latter \emph{computer-use agents} (CUAs).
How an agent should \emph{touch} a computer, however, is far from settled, and existing efforts have diverged into two routes.
\emph{CLI-oriented} agents treat the computer as a programmable surface: they act through shells, scripts, and command-line tools, and observe the resulting text.
\emph{GUI-oriented} agents treat the computer as a screen: they observe screenshots, optionally together with accessibility trees or user interface (UI) structure, and act with mouse-and-keyboard primitives such as click, type, drag, and scroll.

The CLI route is the more mature of the two~\citep{bechard2026i24,CLI-Anything}, and its appeal is structural: LLMs process text natively without visual grounding, and exit codes, unit tests, and file diffs make it easy to check whether an action succeeded, which suits supervised fine-tuning, reinforcement learning, and automatic evaluation alike.
Hybrid systems pair command-line tools with GUI actions inside a single agent~\citep{HybridCUA,QwenUIAgent}, delegating deterministic text-level operations to shells and scripts while falling back on the screen whenever an application exposes no interface.
Choosing the cheaper channel for each step makes this an effective design wherever such interfaces are available.

This report focuses on the GUI route, which asks software for nothing beyond the interface it already gives to humans.
Screenshots let an agent observe closed-source desktop software, design and office tools, and medical and industrial consoles in the same way.
This makes it possible to interact with applications that lack a CLI, an API, or an application-specific integration.
A shared screen lets the user observe the agent's actions and could support interruption, correction, and teaching by demonstration.
Mouse and keyboard actions naturally express visual tasks such as dragging an object on a canvas, editing a slide, or adjusting a slider.
Finally, screen--action trajectories are demonstrations by nature, which makes GUI interaction a directly usable source of training data.
The route draws on a large body of work on GUI grounding~\citep{SeeClick,OS-ATLAS,Aguvis,OmniParser}, end-to-end agents and foundation models~\citep{UI-TARS,UI-TARS-2,OpenCUA,ScaleCUA}, and environments and benchmarks~\citep{OSWorld,OSWorld20,OSWorld-Pro,AndroidWorld,ScreenSpot-Pro}.
The choice of interface remains open.
Some approaches replace screenshots and clicks with structured states and semantic actions~\citep{ASIL}.
We keep the screen as our primary interface.

\begin{figure}[t]
\centering
\includegraphics[trim=2pt 2pt 2pt 2pt]{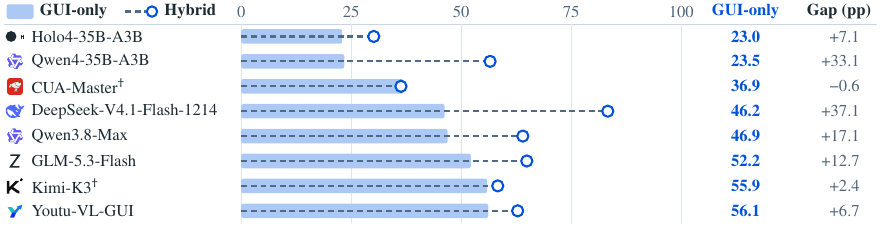}
\captionsetup{width=420pt}
\caption{\textbf{OSWorld scores.}
The gap is the Hybrid score minus the GUI-only score.
Results are for v2.1 unless marked \evalTwo{} (v2.0).
See App.~\ref{app:eval_sources} for score sources and App.~\ref{app:eval_benchmarks}--\ref{app:eval_execution} for evaluation details.}
\label{fig:intro_tool_gap}
\end{figure}

The GUI route is nevertheless challenging: an agent must ground controls precisely on cluttered high-resolution screens, act under partial observability over long horizons where a single misclick is hard to undo, and learn from scarce verifiable trajectories.
Yet meeting these demands is essential for a longer-term goal---letting the user watch, interrupt, and redirect the agent as it works on the user's own screen, as closed systems such as Skydive~\citep{openai2026skydive} illustrate by taking voice or typed instructions and acting across desktop applications.
This setting requires two qualities at once: reliable task completion through the screen alone, and low latency at every turn~\citep{Cua-Speedrun,TClone}.
In the open ecosystem, however, achieving strong GUI-only performance within a compact model remains an open challenge.
First, many published evaluations of open agents allow shell commands or application APIs alongside GUI actions.
For the five baselines with OSWorld~2.1 results in Fig.~\ref{fig:intro_tool_gap}, reported Hybrid scores exceed GUI-only scores by 7.1 to 37.1 points.
Second, as Fig.~\ref{fig:teaser} shows, under strict GUI-only control, the highest scores so far come primarily from models with hundreds of billions to trillions of parameters, whereas bringing comparable long-horizon capability to a compact model remains difficult, especially since refining the execution harness alone reaches a ceiling without stronger policy weights~\citep{tian2026e4}.
Encouraged by the results of leading closed systems, and building on recent open progress in computer-use data, environments, and frameworks~\citep{OpenCUA,ScaleCUA,OpenGCUA,CUA-Lite,MAI-Gym}, we seek to push the capability of compact open GUI-only models through training data, the training paradigm, and reinforcement learning.

We present \OurMethod, an open GUI-only computer-use agent built on a compact model.
The agent acts on the screen the user sees and activates 3B of its 35B parameters per output token.
Data collection, training, and evaluation share one interaction loop: an \emph{environment} owns the desktop and its task state, while a \emph{harness} maintains the conversation and executes the policy's mouse-and-keyboard actions.
Each task is defined around application state that can be initialized and checked programmatically, and a trajectory is retained only when a rule-based checker or a vision--language verifier confirms its outcome.
Training begins with supervised fine-tuning (SFT) on selected turns of these demonstrations, progressing from short contexts to sequences of up to 256K tokens.
The fine-tuned checkpoint is then merged with the base model to recover general capabilities that may weaken during specialization.
During reinforcement learning on live desktops, we preserve the visual context of each turn and use turn-specific penalties and a prefix tree of past attempts to assign credit within each rollout.

Under GUI-only evaluation, \OurMethod delivers competitive performance against other open-source agents across all three desktop platforms, while activating a small fraction of the parameters that the strongest of those agents use.
On macOS, it leads the open-source models in our comparison on both benchmarks, scoring \evalGuiMacAgentBench{}\% on MacAgentBench~\citep{MacAgentBench} and \evalGuiMacArena{}\% on MacArena~\citep{MacArena}.
Across Windows and Ubuntu, it further reaches \evalGuiWindowsAgentArena{}\% on Windows Agent Arena~\citep{bonatti2024j50}, \evalGuiOSWorldVerified{}\% on OSWorld-Verified~\citep{OSWorld-Verified}, and \evalGuiOSWorldTwoOne{}\% on OSWorld~2.1~\citep{OSWorld21}.
The agent also passes \evalGuiWordEval{}\% of the document editing tasks in WordEval~\citep{EvalWordEval}.

\begin{figure}[t]
\centering
\includegraphics[trim=2pt 2pt 2pt 2pt]{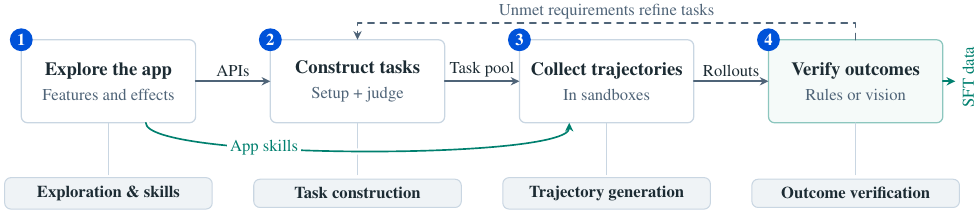}
\caption{\textbf{How the data is built.}
Exploration exposes application features as Python APIs, task construction pairs a reproducible setup with a validated judge, and trajectory generation runs a model in sandboxes.}
\label{fig:data_overview}
\end{figure}

Our contributions are as follows.
\begin{itemize}
  \item \textbf{A compact open GUI-only agent.}
    \OurMethod controls macOS, Windows, and Ubuntu desktops from screenshots and mouse-and-keyboard actions alone while activating only 3B of its 35B parameters per output token.
    Without relying on shells or application APIs, it advances the size--performance Pareto frontier among the open models we compare, leading on both macOS benchmarks and remaining competitive with open-source models an order of magnitude larger on Windows and long-horizon Ubuntu workflows.
  \item \textbf{Verifiable data and selective supervision.}
    We verify demonstrations against application state and supervise only the turns worth imitating, in contexts of up to 256K tokens.
    Fewer than half of the 860,791 assistant turns in our corpus enter the loss, which lets the agent learn from a correction without imitating the mistake that preceded it.
  \item \textbf{Reinforcement learning on live desktops.}
    Starting from the merged policy, we train on complete tasks in an asynchronous loop across platforms, scoring each rollout against the individual requirements of its task.
    Partial credit raises the share of rollout groups with distinguishable outcomes from 34.6\% to 87.4\% across 8,390 groups, and a prefix tree of past attempts raises the accuracy with which a judge locates the decisive error in a failed trajectory from 26.7\% to 39.3\%.
\end{itemize}
\section{Data}
\label{sec:data}

Training a GUI agent requires tasks whose outcome a program can check, and trajectories whose success we can trust.
We construct these tasks from application state, collect trajectories at scale, and verify their outcomes before using them for supervised fine-tuning, as shown in the sandbox pipeline of Fig.~\ref{fig:data_overview}.
Application exploration (Subsec.~\ref{subsec:data_app_skill_tasks}) discovers what an application can do and exposes it as a Python API, whose \emph{writers} build a starting state and whose \emph{readers} inspect the result.
Task construction (Subsec.~\ref{subsec:data_task_construction}) uses these operations to pair a reproducible starting state and user instruction with a judge validated on single-property perturbations.
Trajectory generation (Subsec.~\ref{subsec:data_trajectory_generation}) then runs a model on the task pool with the mined app skills, keeping verified successes for training while feeding unmet requirements back to task design.
Complementing live sandbox rollouts, we also recover trajectories offline from raw screen recordings via event localization and inverse action prediction (Subsec.~\ref{subsec:data_video_trajectories}).

\begin{figure}[t]
\centering
\includegraphics[trim=2pt 2pt 2pt 2pt]{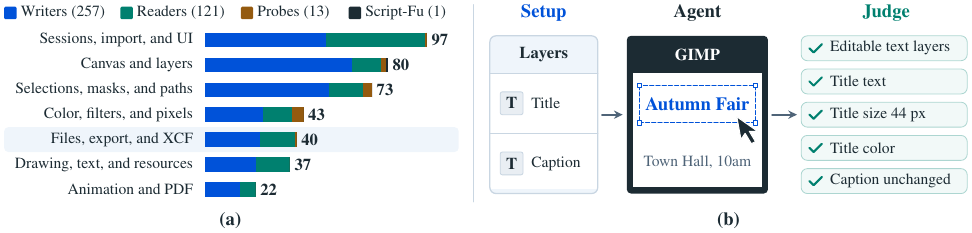}
\caption{\textbf{From application features to verifiable tasks.}
(a) The GIMP~2.10 API catalog by feature area and role.
(b) Setup and judging for the poster task, built from the highlighted row of (a).}
\label{fig:data_gimp_exploration}
\end{figure}

\subsection{App Exploration and Skill-Guided Trajectory Collection}
\label{subsec:data_app_skill_tasks}

A model unfamiliar with an application may generate tasks that cover few features, require unsupported operations, or repeat the same workflow with different inputs.
Even on a feasible task the model may struggle to find the right control or tell whether an action took effect.
Both problems trace back to exploration: task construction can only use features and API operations that exploration has already exposed, and collection proceeds more reliably when the model is told the procedures that are known to work.
We therefore close the loop with exploration: we generate tasks from features discovered through GUI exploration, and to guide trajectory collection for these tasks we reuse procedures distilled from prior interactions.
We call these procedures \emph{app skills}.
Exploration thus sits on both sides of the pipeline of Fig.~\ref{fig:data_overview}: its features and API operations feed the reader and writer catalog used in Subsec.~\ref{subsec:data_task_construction}, and its app skills accompany the task pool into Subsec.~\ref{subsec:data_trajectory_generation}.

\paragraph{Generating tasks from app features.}
An exploration agent navigates the application one screen at a time, tries the available controls, and records their effects in a feature tree.
A task generation agent considers each identified feature when drafting tasks.
It merges tasks that differ only in wording or parameter values, and keeps those that require substantially different procedures.
A task review agent checks for gaps in feature coverage and flags unsupported assumptions about the application's capabilities or initial state.

\paragraph{Refining skills across attempts.}
An app skill specifies when a procedure applies, which actions it comprises, and how to verify its result.
An independent evaluation agent assesses each trajectory against the task requirements.
For successful trajectories, a trajectory analysis agent extracts the action sequence that achieved the goal, its preconditions, and the interface changes that signaled success.
For failed trajectories, it extracts the steps whose effects were verified, identifies the unmet subgoal, diagnoses the failure cause, and records which approaches proved ineffective.
A skill maintenance agent updates the app skills with these findings and tracks unresolved issues.
We accept a new procedure only after the model successfully reuses it in a later attempt that passes evaluation.

\paragraph{Extracting skills from prior trajectories.}
We also extract reusable procedures from individual trajectories and group them by feature within each application.
To decide which procedures belong together, we compare their target objects, intended outcomes, and side effects.
For example, we distinguish saving a copy from overwriting a file, because only the latter modifies the original.
When trajectories disagree on a critical step, we inspect the corresponding actions and the screenshots taken before and after them.
If the conflict remains unresolved, we set the procedure aside.

\paragraph{Collecting new trajectories.}
Guided by the relevant app skills, the model interacts with the application to generate candidate trajectories for each task.
A trajectory enters the final collection only if the evaluation agent independently verifies that the model achieved the requested outcome and satisfied all task constraints.

\subsection{Task Construction}
\label{subsec:data_task_construction}

Each task pairs a reproducible starting state with checks for what the agent must change and what it must preserve.
For example, a user asks the agent to edit a poster in GIMP: ``Change its title to \emph{Autumn~Fair} while keeping both the title and the caption editable.''
Flattening the poster can leave its appearance unchanged, so we inspect the saved XCF file to verify that the new title and the original caption remain on separate text layers.

\paragraph{Exploring application features.}
We begin from the application itself rather than from a wish list of instructions.
Exploration agents exercise a feature through the GUI and trace its effects in the application or in its saved files.
They then expose each feature as a Python API whose operations fall into four roles: \emph{writers} reproduce a state, \emph{readers} inspect it without modifying it, \emph{probes} measure a property but need a temporary state change to do so, and a single generic Script-Fu entry exposes the application's built-in scripting console.
We group operations by the state they access, so that one component creates, edits, and reads text layers in XCF files.
The GIMP catalog in Fig.~\ref{fig:data_gimp_exploration}(a) contains 392 operations across 46 components, 43 of which support both reading and writing.
Every task is assembled from these operations: its setup composes writers, and its judge calls readers or probes with the resulting state restored afterwards.
Coverage, defined below, is computed only over concrete feature operations; probes and Script-Fu are never credited as feature coverage.

\paragraph{A common Python interface.}
Every task exposes the same pair of entry points, which keeps setup and judging symmetric.
A task class binds a user instruction to a \emph{setup} method and a \emph{judge} method.
In the poster task of Fig.~\ref{fig:data_gimp_exploration}(b), setup creates two editable text layers and opens the file in GIMP.
Both the writer that builds this state and the reader that inspects it after the GUI edit come from the highlighted component row of Fig.~\ref{fig:data_gimp_exploration}(a).
Once the agent finishes, writers are disabled and the judge runs: the XCF reader reports the saved font size and its unit, and the judge checks that the size is 44 pixels.
Because the criterion is encoded inside the task, the same reader is reused for any requested size.

\paragraph{Application and feature coverage.}
Coverage statistics reveal where the catalog is thin and therefore which features a new task should exercise.
We count each application once per task and track the share of task appearances attributable to the five most frequent applications.
Within each application, we enumerate the exposed Python methods and distinguish three levels of evidence: a task can reference an operation in code, invoke it at runtime, or exercise it in a verified run.
We record \emph{probes} separately because, unlike readers, they require temporary state changes before a property can be measured, such as selecting a region to measure its mean color.
Since that selection is not part of the requested outcome, a probe never counts as evidence that a feature was exercised.
Script-Fu is GIMP's built-in console for scripting the application; because one entry can perform almost any operation, it is too generic to stand for any single feature.
The generic Script-Fu entry therefore counts toward the API total but is excluded from feature coverage, as are probes.

This distinction guides task design.
If tasks rarely exercise an existing reader, we design a request whose outcome depends on it.
If the reader is missing, we explore the application further.
GIMP~2.10, for example, applies a blur without retaining the filter settings, so we add a reader that measures how gradually pixel intensity changes across an initially sharp edge.

\begin{table}[t]
  \centering
  \caption{\textbf{Workbook rewards} computed using Eq.~\ref{eq:data_reward}.
  Keeping the original intact is mandatory, so violating it sets the reward to zero.}
  \label{tab:data_workbook_checks}
  \reportTableStyle
  \begin{tabular*}{\linewidth}{@{\extracolsep{\fill}}lcccc@{}}
    \toprule
    \reportHead{Final state} & \reportHead{Copy exists} & \reportHead{B2 correct} &
    \reportHead{Original intact} & \reportHead{Reward $\uparrow$} \\
    \midrule
    Edit left unsaved & No & No & Yes & 0 \\
    Unedited copy saved & Yes & No & Yes & 0.5 \\
    Both files contain the edit & Yes & Yes & No & 0 \\
    Only the copy updated & Yes & Yes & Yes & \textbf{1} \\
    \bottomrule
  \end{tabular*}
\end{table}

\paragraph{Task difficulty.}
We estimate difficulty from the length of an efficient solution and from how far an error can propagate.
Editing a title affects a single layer, whereas in a sales-reporting task retaining a void invoice can corrupt the regional totals in a workbook, a report, and a slide deck.
We vary the number of dependent decisions, application switches, and constraints, as well as the effort needed to recover from an error.
Success rates are reported separately, since they depend on the model and its interaction budget.

\paragraph{Task diversity.}
Instructions that look different can still demand the same set of decisions.
Changing which invoices are returns alters the calculations and both downstream documents, whereas renaming the workbook leaves the decisions unchanged.
We therefore group tasks by prototype, cluster near-duplicate instructions, and flag repeated templates after masking quoted strings, paths, and numbers.
This lets us identify workflows that recur under many different names.

\paragraph{Validating the judge.}
A judge that accepts an incorrect state is worse than no judge at all, so every judge is validated before the task enters the pool.
A reference solution constructs the target state programmatically, leaving the agent free to choose its own path through the GUI, and the judge must reject the initial state, accept the reference solution, and reject every single-property perturbation of it: the poster judge rejects all four flawed submissions we test, which err in the title text, size, color, or caption, respectively.
The catalog from exploration is what makes these tests possible: every setup call dispatches to writers, and every judge call dispatches to readers or probes.
A task graduates from this stage only with a validated judge; the validated judges, together with their setup methods, form the task pool consumed by the next subsection.
App.~\ref{app:data_judge} states the validation protocol.

\paragraph{Fine-grained rewards for long tasks.}
A binary verdict discards most of the information that a long task produces, giving identical feedback for a missing slide deck and an untouched workspace.
We therefore score individual requirements with binary checks or fractional grades.
For example, the formula grade is $18/24$ if 18 of 24 invoice rows contain a formula with the correct value.
These per-requirement scores also give reinforcement learning a dense signal on tasks whose full completion is rare.
For partial-credit training, we combine scores $r_j\in[0,1]$ with weights $w_j$, and violating a mandatory constraint sets the reward to zero,
\begin{equation}
  R = \mathbf{1}\{\text{all mandatory constraints hold}\}
      \frac{\sum_j w_j r_j}{\sum_j w_j}.
  \label{eq:data_reward}
\end{equation}
Consider the instruction: ``\emph{Set cell B2 to 12 and save a copy as April.xlsx.
Keep the original unchanged.}''
Saving \texttt{April.xlsx} and setting its cell B2 to 12 earn equal credit, whereas changing the original yields zero reward.
Tab.~\ref{tab:data_workbook_checks} shows how failed attempts receive different rewards and thus yield nonzero within-group advantages.

\begin{figure}[t]
  \centering
\includegraphics[trim=2pt 2pt 2pt 2pt]{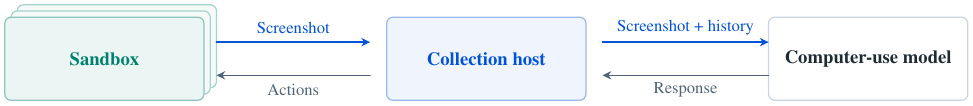}
  \caption{\textbf{Centralized trajectory collection.}
  One host, one observation--action loop per sandbox.
  A single host coordinates more than 100 sandboxes concurrently and routes each parsed action back to the session it came from.}
  \label{fig:data_trajectory_collection}
\end{figure}

\subsection{Trajectory Generation}
\label{subsec:data_trajectory_generation}

This stage turns each task in the pool built above into attempted trajectories, each of which is then verified by the task's rule-based checker or by a visual verifier.
Only attempts that pass verification are kept for supervised fine-tuning.

\paragraph{Centralized execution.}
At scale, collecting desktop trajectories becomes as much a scheduling problem as a modeling one.
In the collection harness shown in Fig.~\ref{fig:data_trajectory_collection}, a single host coordinates more than 100 sandboxes concurrently.
At each turn, the host receives a screenshot from a sandbox and forwards it to the model together with the task instruction and that session's history.
The host parses the response and routes the actions back to the same sandbox, which executes them in sequence.
We log observations, responses, and executed actions until the agent halts or reaches the turn limit.

\paragraph{Checking task outcomes.}
Two verification paths allow us to cover both programmatically checkable tasks and tasks that only a human-like reader can assess.
When a task has a rule-based checker, we run it directly on the resulting environment state.
A spreadsheet checker, for instance, may inspect a cell to verify that it holds the requested formula.
To broaden task coverage, we also collect trajectories for requests that are hard to verify reliably in code, such as rearranging a chart so that all its labels are legible.
For these tasks, a vision--language model verifies the outcome from the recorded interaction.

\paragraph{Visual verification.}
The verifier must judge what actually happened, not what the agent claims happened, so we build a separate record that omits the agent's terminal status and closing message while preserving the actions exactly as issued.
The verifier reads actions and screenshots jointly, interleaved in chronological order and with the final screen marked, so that it can distinguish a wrong outcome from an unobservable one.
In a single pass, it checks the actions against visible changes and determines whether the final screen satisfies every requirement, separating failure from insufficient evidence: overlapping labels count as a failure, whereas a dialog obscuring the chart leaves the outcome unknown.
If the verifier confirms success, we retain the original trajectory for supervised fine-tuning.
App.~\ref{app:data_verification} describes how we remove the agent's self-assessments and subsample screenshots.

\subsection{Recovering Trajectories from Screen Recordings}
\label{subsec:data_video_trajectories}

Screen recordings capture a user's full interaction with an application but lack a synchronized, structured action log.
We convert such recordings into supervised fine-tuning trajectories in two stages: temporal localization followed by inverse action prediction.
Trained on trajectories with ground-truth action timestamps, the localization model processes consecutive short clips alongside the task description to predict the start and end times of each mouse or keyboard event.
Mapping these intervals back to the original timeline, we compare the frames before and after each candidate event to filter out passive animations and page loads.

\paragraph{Recovering actions.}
For each retained interval, an inverse dynamics model---trained on trajectories with ground-truth actions---infers the executed operation and its arguments from the interface state before and after the event.
At inference time, the model conditions on the video title as a coarse task description, earlier screenshots, and the boundary frames of the interval, combining local visual changes with interaction history to recover fine-grained parameters such as both endpoints of a drag or the exact text typed.
The recovered operations are then formatted as standard \texttt{computer\_use} calls.

\paragraph{Constructing task instructions and trajectories.}
To support goal-directed learning, a vision--language model synthesizes a single user instruction for the entire demonstration from representative frames, time-aligned captions, and the recovered action sequence, specifying the target outcome and constraints without prescribing step-by-step actions.
For each step, we select a stable frame after the preceding action has taken effect as the current observation, verify that the next recovered action is consistent with this visible state, and assemble the time-ordered observation--action pairs into the same trajectory format used for live interactions.
Crucially, post-action frames are used only offline to recover and validate each action; during supervised fine-tuning, the policy predicts the next action strictly from the task instruction, the current screenshot, and the preceding interaction history.
\begin{figure}[t]
  \centering
\includegraphics[trim=2pt 2pt 2pt 2pt]{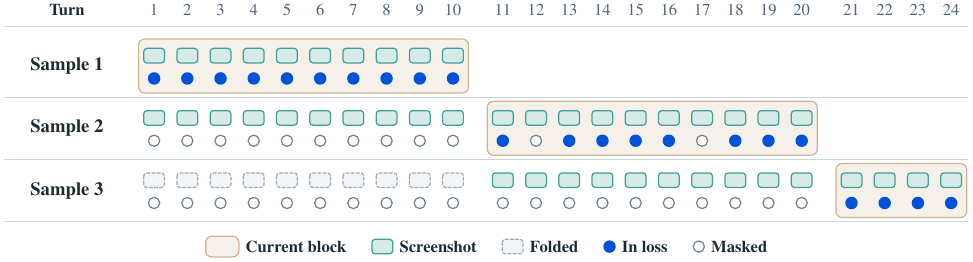}
  \caption{\textbf{Turn-masked training samples from a 24-turn demonstration.}
  Only selected responses in each shaded block contribute to the loss. In Sample~3, text placeholders replace the first ten screenshots.}
  \label{fig:sft_blocks}
\end{figure}

\section{Supervised Fine-Tuning and Model Merging}
\label{sec:supervised_finetuning}

We teach the policy to operate macOS, Windows, and Ubuntu through supervised fine-tuning (SFT) on desktop demonstrations.
We select which turns to imitate, extend training from short to long contexts, and merge the resulting policy with the base model before online training.

\subsection{Learning from Selected Turns}
\label{subsec:sft_blocks}

\paragraph{Action representation.}
Given the instruction, interaction history, and current screenshot, the policy generates a response that may include reasoning, a brief description, and one or more \texttt{computer\_use} calls.
We count each assistant response as one turn, even if it contains multiple calls, and each call encodes an action and its arguments as JSON in the response text.
The policy predicts one point for a click and both endpoints for a drag, with each coordinate normalized to $[0,1000]$.
It can also type, use keyboard shortcuts, and report success or failure.

\paragraph{Selecting supervision targets.}
Even when a collected trajectory ultimately completes the task, it is rarely worth imitating at every turn.
During multi-step interaction, the agent may take detours, misclick a control, or enter an incorrect value before correcting itself.
When asked to set a calendar reminder for 10:00~p.m., for example, the agent might first create the reminder for 10:00~a.m. by mistake, notice the error on screen, delete the wrong entry, and then set the reminder for 10:00~p.m.
Supervising the entire trajectory would train the policy to reproduce the initial mistake, whereas simply removing the erroneous turns from the transcript would leave the subsequent deletion and correction ungrounded in the observed screen state.
We therefore use step-level judgments from a vision--language model to flag unhelpful or erroneous responses even within successful trajectories, and apply a binary mask over assistant turns.
Masked responses are excluded from the loss but retained in the interaction history as context for later turns (Fig.~\ref{fig:sft_blocks}), allowing the policy to learn how to recover from a mistake without learning to make it.

\paragraph{Constructing training samples.}
Blocks let us supervise many turns per forward pass while keeping each prediction causally honest.
We partition each trajectory into consecutive blocks of ten turns, including turns excluded from supervision, and the final block may be shorter.
As Fig.~\ref{fig:sft_blocks} shows, we combine each block containing at least one selected response with its preceding interaction history to form a training sample.
Only selected responses in the current block contribute to the loss, so a response supervised in one sample serves only as context in subsequent samples.
Causal attention allows us to supervise multiple responses in a single forward pass while restricting each prediction to its preceding context.

\paragraph{Folding screenshots.}
Long demonstrations exceed any image budget, so we drop pixels rather than history.
We adapt the screenshot folding strategy of Qwen-CUA~\citep{Qwen-CUA} to SFT.
At the end of each block, we count screenshots across the entire training sample.
When the count exceeds 20, we replace the oldest ten with text placeholders and repeat as needed, retaining the associated reasoning and actions.
Sample~3 of Fig.~\ref{fig:sft_blocks} shows this substitution for the first ten screenshots, which keeps all text in context.
If a single observation contains multiple screenshots, we keep them together, so a training sample may retain slightly more than 20 screenshots.

\paragraph{Weighting reasoning tokens.}
Reasoning should support action prediction, not dominate it.
Within a selected response, reasoning tokens can far outnumber action tokens, so we weight them by $0.2$ in the token-averaged negative log-likelihood and leave every other supervised token at $1$ (App.~\ref{app:sft_loss}).

\begin{table}[t]
  \centering
  \caption{\textbf{Supervised fine-tuning schedule.}
  Updates counts optimizer steps over the two epochs of each stage.}
  \label{tab:sft_schedule}
  \reportTableStyle
  \begin{tabular*}{\linewidth}{@{\extracolsep{\fill}}lrrccc@{}}
    \toprule
    \reportHead{Stage} & \reportHead{Samples} & \reportHead{Supervised turns} &
    \reportHead{Samples/epoch} & \reportHead{Updates} & \reportHead{Learning rate} \\
    \midrule
    Short & 65,065 & 284,840 & 107,200 & 134
          & $5\times10^{-6}\to5\times10^{-7}$ \\
    Long  & 13,515 & 74,683 & 17,540 & 21
          & $5\times10^{-7}\to1\times10^{-7}$ \\
    \bottomrule
  \end{tabular*}
\end{table}

\subsection{Short- and Long-Context Training}
\label{subsec:sft_schedule}

Training samples vary in length far more than blocks do.
Although each block contains at most ten turns, the corresponding training sample also includes the preceding interaction history.
We therefore fine-tune Qwen4-35B-A3B~\citep{Qwen4-35B-A3B} in two stages, progressing from short to long contexts.

\paragraph{Training data.}
Selective supervision keeps less than half of the available turns in the loss.
Our training set combines samples constructed from 29,655 trajectories with 794 additional samples in which only the final response is supervised.

\paragraph{Sequence length.}
The two stages split the corpus by token count rather than by task type.
For each of the 78,580 training samples, we count tokens after applying the chat template and expanding image placeholders.
The short-context stage uses samples with fewer than 40K tokens, while the long-context stage uses those with 40K to 256K tokens.
Tab.~\ref{tab:sft_schedule} summarizes the data distribution and training schedule for each stage, where the sample and supervised turn counts precede resampling and only the per-epoch sample count includes repetitions.

\paragraph{Optimization.}
We freeze the vision encoder and multimodal projector and train the language model in BF16.
Each stage runs for two epochs at a global batch size of 1,600 samples, and App.~\ref{app:sft_optimization} gives the optimizer and learning-rate settings.

\subsection{Model Merging Before Reinforcement Learning}
\label{subsec:model_merging}

Before reinforcement learning (RL), we merge the SFT checkpoint with the base model to recover general capabilities while retaining the GUI skills learned from demonstrations.
Let $\theta_0$ and $\theta_{\mathrm{SFT}}$ denote the weights of Qwen4-35B-A3B before and after SFT, respectively.
We initialize the RL policy by linear interpolation~\citep{wortsman2022robust},
\begin{equation}
  \theta_{\mathrm{init}} = (1-\alpha)\,\theta_0 + \alpha\,\theta_{\mathrm{SFT}},
  \qquad 0 \leq \alpha \leq 1.
  \label{eq:merge_init}
\end{equation}
Here $\alpha$ is the fraction of the SFT update retained in the initial policy.
\section{Reinforcement Learning}
\label{sec:reinforcement_learning}

\begin{figure}[t]
\centering
\includegraphics[trim=2pt 2pt 2pt 2pt]{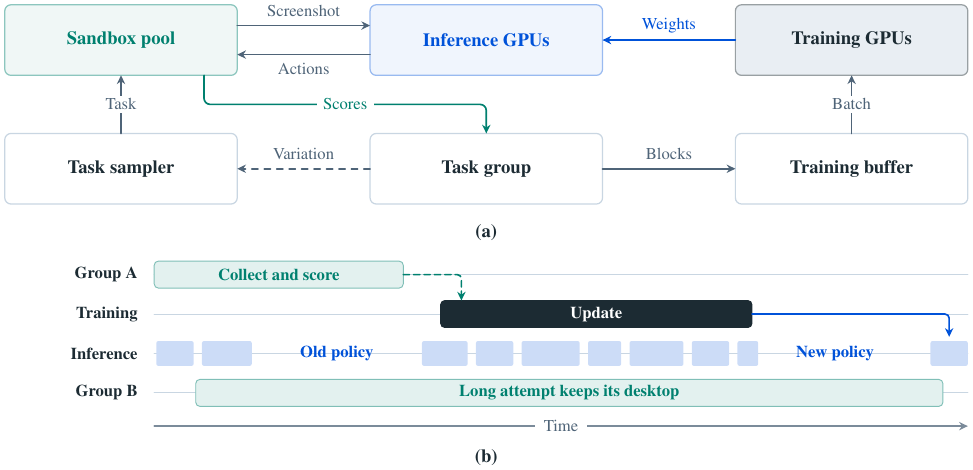}
\caption{\textbf{Asynchronous desktop RL.}
(a) The sandbox, inference, and training pools, sized independently.
(b) A schematic timeline for two rollout groups spanning a policy update.}
\label{fig:rl_async}
\end{figure}

We initialize the policy for reinforcement learning with the merged weights $\theta_{\mathrm{init}}$ from Eq.~\ref{eq:merge_init}.
The agent now takes actions on live desktops to complete tasks and learns from their verified outcomes.
Long tasks pose two problems: a single slow application can hold up an entire batch of rollouts, and a single late mistake can obscure dozens of correct decisions.
We address the first problem by scheduling desktop interaction, inference, and training independently.
For the second, we use rule-based rewards to compare rollouts on the same task and a prefix tree of earlier rollouts to assign credit \emph{within} each trajectory.

\subsection{Fully Asynchronous RL Across Platforms}
\label{subsec:rl_async}

\paragraph{Decoupled desktop, inference, and training pools.}
Desktops, inference, and training scale differently, so we size them separately.
The three pools in Fig.~\ref{fig:rl_async} handle desktop sessions, model inference, and policy training, respectively.
The same training loop supports macOS, Windows, and Ubuntu through the interface of Sec.~\ref{sec:environments_harness}.
Each rollout keeps its desktop from setup through verification, so while one application loads or saves a file, the inference pool can serve the next request from any other ready session.
This separation lets us adjust desktop concurrency, inference capacity, and training batch size independently as the task mix changes.

\paragraph{Asynchronous collection of rollout groups.}
Rollouts within a group must all finish before they can be compared, but different groups need not finish at the same time.
Each task draw launches a group of independent rollouts with the same instruction, initial state, and acceptance criteria, and workers release each desktop as soon as its rollout has been scored.
We wait for outcomes within a group to compare its rollouts, but groups finish independently.
Workers send training blocks from ready groups to a bounded buffer, which can evict older groups to make room for new ones, and the learner draws a batch as soon as enough blocks are available.
Publishing weights requires coordination with the inference pool, but an ongoing rollout keeps its desktop and can use the updated policy on its next turn.
The timeline in Fig.~\ref{fig:rl_async}(b) shows one group supplying training blocks once it completes while an attempt in another group spans a policy update.
We record the token probabilities of the behavior policy for the policy-lag correction described in App.~\ref{app:rl_details}.

\paragraph{Context folding for long rollouts.}
Each response must be trained with the visual context that produced it.
As in Qwen-CUA~\citep{Qwen-CUA}, successive turns share a causal training block until the folding rule of Subsec.~\ref{subsec:sft_blocks} removes older screenshots or the block reaches the token budget.
We then start a new block with the retained history, masking earlier responses so that each response is trained once, while the agent continues the same task throughout.
We retain a separate advantage for each supervised token, so turns in the same block can receive credit of opposite signs (App.~\ref{app:rl_credit}).
An optional sampler lowers the sampling probability of tasks whose recent rollout groups repeatedly tie, since a task is informative only while its rollouts still disagree (App.~\ref{app:rl_sampling}).

\subsection{Fine-Grained Verifiable Rewards}
\label{subsec:rl_rewards}

\begin{figure}[t]
\centering
\includegraphics[trim=2pt 2pt 2pt 2pt]{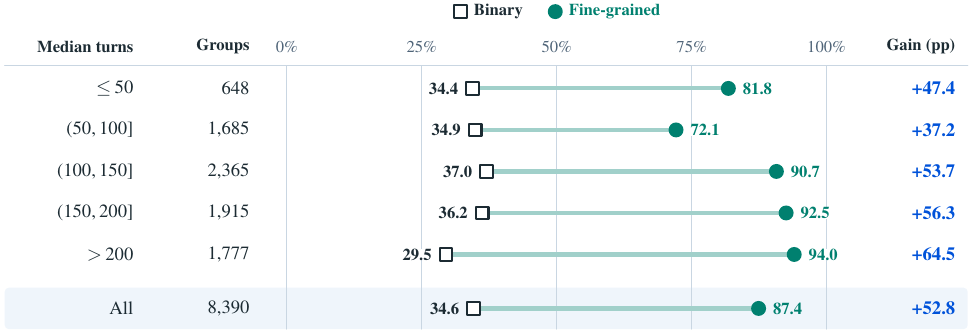}
\caption{\textbf{Reward density by median turn count.}
Gain is the percentage-point difference between the fine-grained and binary densities.}
\label{fig:rl_reward_density}
\end{figure}

\paragraph{Rule-based rewards and group-relative advantages.}
Within a group, what matters is not whether a rollout succeeded but how it ranks against its siblings.
For tasks with executable rules, we score the final workspace against the individual requirements of Subsec.~\ref{subsec:data_task_construction} and keep the binary verdict separately.
In Tab.~\ref{tab:data_workbook_checks}, saving an unedited copy earns partial credit.
Overwriting the original violates a mandatory constraint and earns zero.
Both count as valid failures.
We exclude runs from the comparison only if setup fails or verification is unavailable.
For the valid rollouts $\mathcal V$ in a group, we compute the relative advantage~\citep{shao2024deepseekmath}
\begin{equation}
  A_i=\frac{R_i-\mu_{\mathcal V}}{\sigma_{\mathcal V}+10^{-6}},
  \qquad
  \mu_{\mathcal V}=\frac{1}{|\mathcal V|}\sum_{j\in\mathcal V}R_j,\quad
  \sigma_{\mathcal V}^2=\frac{1}{|\mathcal V|}\sum_{j\in\mathcal V}(R_j-\mu_{\mathcal V})^2.
  \label{eq:rl_task_advantage}
\end{equation}
Each rollout contributes one score $R_i$, regardless of its length or number of blocks.

\paragraph{Binary rewards versus partial credit.}
Binary rewards collapse precisely where long tasks need signal most: all rollouts receive zero task advantage when their scores tie, and when a long sequence of required decisions makes complete success rare, most groups tie at zero (App.~\ref{app:rl_density}).
A partial reward can still distinguish how far the agents got, even though the verifier runs only at the end.
We measure \emph{reward density} as the fraction of groups whose largest and smallest scores differ by more than $10^{-6}$.
To test whether partial credit recovers informative groups that a binary reward discards, we apply both scoring rules to the same 8,390 groups of eight rollouts from the long-context run described in Tab.~\ref{tab:rl_long_context}, which retains prior reasoning across folds.
Scores differ in 2,903 groups (34.6\%) with binary rewards and in 7,330 groups (87.4\%) with partial credit.
All 4,427 additional groups come from the 5,175 groups in which no rollout fully succeeds.
At the same time, mean within-group score variance falls from 0.0614 to 0.0402, because partial scores narrow the gap between a success and a near miss while breaking ties among failures.
The takeaway is that partial credit converts most previously degenerate groups into usable comparisons at the cost of a smaller but better-distributed score spread.

\paragraph{Reward density by rollout length.}
We next ask where this effect concentrates since the argument above predicts the largest gain on the longest episodes.
Each group in Fig.~\ref{fig:rl_reward_density} contains eight valid completed attempts, and only full scores count as binary successes.
The largest gap occurs in groups with a median rollout length above 200 turns: reward density rises from 29.5\% with binary rewards to 94.0\% with partial credit.
These groups span several task mixes and policy versions, so the paired design follows the same groups across both scoring rules.
To hold the policy fixed as well, we restrict the analysis to the 204 groups in which all eight rollouts used the same policy version throughout, and reward density again rises, from 29.4\% to 73.5\%.
Partial credit therefore helps most exactly where binary outcomes are sparsest, and the effect survives a control for policy drift.

\subsection{Prefix-Tree Credit Assignment Within a Trajectory}
\label{subsec:rl_prefix_tree}

\begin{figure}[t]
\centering
\includegraphics[trim=2pt 2pt 2pt 2pt]{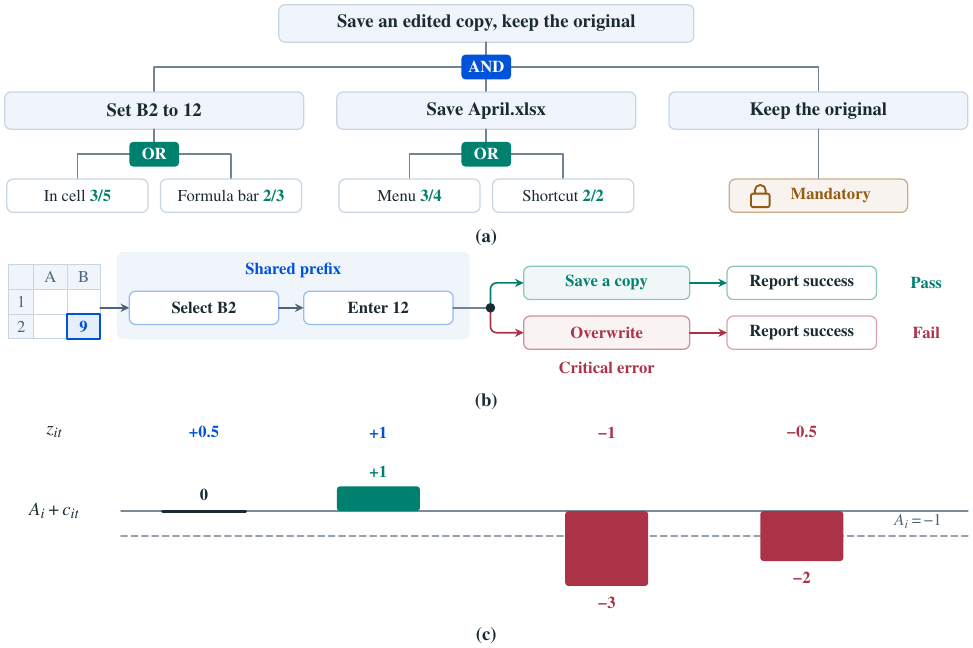}
\caption{\textbf{Prefix-tree credit for the workbook task in Tab.~\ref{tab:data_workbook_checks}.}
(a) Methods with successes over attempts.
(b) Two new attempts.
(c) Turn coefficients $z_{it}$ and credits $A_i+c_{it}$ for the failed attempt.}
\label{fig:rl_prefix_tree}
\end{figure}

\paragraph{Limits of rollout-level credit.}
A group-level score still says nothing about which turn caused the outcome.
Two agents both set cell B2 to 12.
One then saves a copy while the other overwrites the original.
Broadcasting the episode advantage would penalize the correct edit in one rollout and reward detours in the other.
Past rollouts on the same task help identify the consequential decision.

\paragraph{AND--OR graph of subgoals and methods.}
Many action sequences realize only a few recurring strategies.
Given an instruction and an initial state, we therefore represent the solution space as an AND--OR structure.
An \textbf{AND} node represents a workflow whose subgoals must all be met, though their order can vary: the agent can copy the workbook first or edit it and then save a copy.
An \textbf{OR} node lists alternative methods for one atomic goal.
We share subgoals across parents in a directed acyclic graph, so different actions can yield the same \emph{prefix} of achieved subgoals.

\paragraph{Construction and method counts.}
We build the structure offline from eight earlier policy rollouts per covered task, and annotate each method with the distinct rollouts that used it and the number that ultimately succeeded (App.~\ref{app:rl_tree_build}).
Counts summarize how often a method has worked, without claiming to explain why.
In Fig.~\ref{fig:rl_prefix_tree}(a), where two of the eight illustrative attempts save the workbook in place, three of the four rollouts that use the menu succeed and the fourth may use a wrong filename, so the counts alone cannot tell us whether opening the menu is a mistake.
We freeze the graph and counts during training, and rebuild the tree offline from a fresh group of rollouts if the setup or verifier changes or new strategies emerge.

\paragraph{Tree-guided scoring of individual turns.}
The tree informs a judge, never the policy.
It guides a text-only judge after the rollout ends, and the policy never sees it.
In one call, the judge reads the instruction, goal hierarchy, methods, and historical counts, together with the current turn sequence and binary verdict, and assigns each turn a signed coefficient $z_{it}$.
The judge assigns $+1$ for a decisive correct choice, $+0.5$ for routine progress, and $0$ for a neutral turn.
It assigns $-0.5$ for a detour, a corrected mistake, or a turn that compounds an earlier failure.
The first error that puts the agent on a path from which it never recovers receives $-1$.
Fig.~\ref{fig:rl_prefix_tree}(b) adds two attempts, one that saves a copy and one that overwrites the original.
A shortcut and a menu command can both save a copy, so neither is an error by itself, whereas the critical error occurs when the agent overwrites the original and never restores it.

\begin{table}[t]
  \centering
  \caption{\textbf{Offline evaluation of turn credit.}
  Each $+$ row separately adds the indicated evidence to the instruction, turns, and verdict of the current attempt. Best values in \textbf{bold}.}
  \label{tab:rl_tree_credit}
  \reportTableStyle
  \begin{tabular*}{\linewidth}{@{\extracolsep{\fill}}lcccc@{}}
    \toprule
    \multirow{2}{*}{\reportHead{Evidence for turn credit}} &
    \multicolumn{2}{c}{\reportHead{All 301 scored rollouts}} &
    \multicolumn{2}{c@{}}{\reportHead{138 failures with a localizable error}} \\
    \cmidrule(lr){2-3}\cmidrule(l){4-5}
    & \reportHead{Cosine $\uparrow$} & \reportHead{Wrong-sign mass $\downarrow$} &
    \reportHead{Negative credit on correct turns $\downarrow$} & \reportHead{Hit@1 $\uparrow$} \\
    \midrule
    Episode advantage alone         & 0.305 & 0.345 & 36.6\% & 22.5\% \\
    Judge, current attempt only     & 0.481 & 0.212 & 24.0\% & 26.7\% \\
    \quad + One successful attempt  & 0.490 & 0.202 & 23.4\% & 30.0\% \\
    \quad + Acceptance criteria     & 0.498 & 0.201 & 22.2\% & 31.9\% \\
    \quad + Tree without counts     & 0.505 & 0.197 & 22.6\% & 37.4\% \\
    \quad + Tree with counts        & \textbf{0.512} & \textbf{0.193} & \textbf{21.4\%} & \textbf{39.3\%} \\
    \bottomrule
  \end{tabular*}
\end{table}

\paragraph{From turn scores to group-centered advantage corrections.}
Turn-level credit must change the ranking inside a trajectory without changing the group's mean.
We scale the coefficients by the magnitude of the episode advantage and center the resulting terms across \emph{all retained, labeled turns in the task group} $\mathcal T$,
\begin{equation}
  b_{it}=\lambda |A_i|z_{it},\qquad
  c_{it}=b_{it}-\frac{1}{|\mathcal T|}\sum_{(j,s)\in\mathcal T}b_{js},\qquad
  A^{\mathrm{turn}}_{it}=A_i+c_{it},\qquad \lambda=2.
  \label{eq:rl_tree_credit}
\end{equation}
For two turns $t$ and $s$ in the same rollout, their credit difference is $\lambda|A_i|(z_{it}-z_{is})$.
In Fig.~\ref{fig:rl_prefix_tree}(c), selecting B2 is routine progress, while entering 12 completes the shared subgoal: for $A_i=-1$ and a group mean of zero for $b_{it}$, the edit receives $-1+2=+1$ and the overwrite receives $-1-2=-3$.
The corrections sum to zero across the group, although an individual trajectory's mean can change.
If all scores tie, no tree is available, or judging fails for the group, we set $c_{it}=0$.
In the token-level advantage defined by Eq.~\ref{eq:rl_turn_advantage}, each correction applies only to the response tokens of its turn.

\paragraph{Offline evaluation of turn credit.}
We use Qwen3.6-27B~\citep{Qwen3.6-27B} as the judge ($\lambda=2$) on 6,020 turns from 38 held-out groups of eight rollouts.
We build the trees from separate rollouts.

On the 138 failures with a localizable error, Hit@1 measures how often the lowest-credit turn falls within one turn of the annotated error (Tab.~\ref{tab:rl_tree_credit}).
Hit@1 rises from 26.7\% with the current attempt alone to 30.0\% with a successful example or 31.9\% with the acceptance criteria.
With the prefix tree, the judge reaches 37.4\% without method counts and 39.3\% with them.

In these failures, the episode advantage alone assigns 36.6\% of all negative credit to correct turns such as the shared edit in Fig.~\ref{fig:rl_prefix_tree}.
This share falls to 24.0\% when the judge sees only the current attempt and to 21.4\% with the tree and its counts.
Across all rollouts, we measure \emph{wrong-sign mass} on the 4,976 turns with nonzero reference credit.
Under the same three settings, the share of absolute credit that penalizes correct actions or rewards mistakes falls from 0.345 to 0.212 to 0.193 (App.~\ref{app:rl_analysis}).

\begin{figure}[t]
  \centering
\includegraphics[trim=2pt 2pt 2pt 2pt]{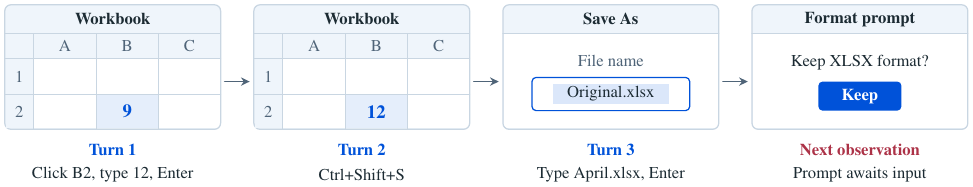}
  \caption{\textbf{Verifying a workbook save.}
  Actions appear below the screen the agent saw before each turn, and the last screen still asks for confirmation.}
  \label{fig:harness_example}
\end{figure}

\section{Environments and Harness}
\label{sec:environments_harness}

The policy and the evaluator see the same desktop through different windows.
The policy sees screenshots, whereas the evaluator can inspect what the application actually saved.
Fig.~\ref{fig:harness_example} illustrates the difference: the edit looks correct on screen, but a dialog is still waiting for confirmation.
We use the same interaction loop for collecting demonstrations, online reinforcement learning, and evaluation.
The \emph{environment} owns the desktop and its task state, while the \emph{harness} maintains the conversation, translates model responses into actions, and decides when to request the next observation.

\begin{table}[t]
  \centering
  \caption{\textbf{Desktop control scores} (0--100, $\uparrow$).
  The \textbf{best} and \underline{second-best} open-source scores per column span all tool settings and exclude OSWorld~2.0 results (\evalTwo).
  Outside the Hybrid column, scores are GUI-only unless marked \evalHybrid{} (Hybrid), and \evalSelfMark{} marks our own evaluations.}
  \label{tab:eval_desktop}
  \scoreTableStyle
  \begin{tabular*}{\linewidth}{@{\extracolsep{\fill}}l*{7}{c}@{\hspace{2pt}}}
    \toprule
    \scoreHead{Model} & \scoreHead{Parameters\\{\footnotesize\mdseries total / active}} &
    \scoreHead{MacAgentBench} & \scoreHead{MacArena} &
    \scoreHead{Windows\\Agent Arena} & \scoreHead{OSWorld-\\Verified} &
    \multicolumn{2}{c@{\hspace{2pt}}}{\reportHead{OSWorld~2.1}} \\
    \cmidrule(l){7-8}
    & & & & & & \reportHead{GUI-only} & \reportHead{Hybrid} \\
    \scoreGroup{8}{Closed-source models}
    Claude Sonnet 5~\hfilll\citep{EvalSonnet5Card} & \evalUnknown & \evalDash & \evalDash & \evalDash & \evalRep{81.2} & \evalRep{57.0} & \evalDash \\
    Claude Sonnet 5.5~\hfilll\citep{EvalSonnet55Card} & \evalUnknown & \evalDash & \evalDash & \evalDash & \evalDash & \evalRep{80.1} & \evalDash \\
    GPT-5.6 Luna~\hfilll\citep{EvalGPT56} & \evalUnknown & \evalDash & \evalDash & \evalDash & \evalRep{77.3} & \evalRep{46.3}\evalTwo & \evalRep{45.6}\evalTwo \\
    GPT-5.6 Sol~\hfilll\citep{EvalGPT56} & \evalUnknown & \evalDash & \evalDash & \evalRep{70.0} & \evalRep{83.6} & \evalRep{59.0}\evalTwo & \evalRep{70.4} \\
    GPT-6.1 Terra (Max)~\hfilll\citep{GPT61Terra} & \evalUnknown & \evalDash & \evalDash & \evalDash & \evalDash & \evalDash & \evalRep{74.2} \\
    GPT-6.2 Sol~\hfilll\citep{GPT62Sol} & \evalUnknown & \evalDash & \evalDash & \evalDash & \evalDash & \evalRep{78.0} & \evalRep{75.5} \\
    \midrule
    \scoreGroup{8}{Open-source generalists}
    Qwen3.8-Max~\hfilll\citep{EvalQwen38Report} & \evalMoE{2.4T}{95B} & \evalRep[\underline]{74.3}\evalHybrid & \evalDash & \evalDash & \evalRep{82.8} & \evalRep{46.9} & \evalRep{64.0} \\
    Qwen4-35B-A3B~\hfilll\citep{Qwen4-35B-A3B} & \evalMoE{35B}{3B} & \evalSelf{67.0} & \evalSelf{83.3} & \evalSelf{61.0} & \evalSelf{40.1} & \evalSelf{23.5} & \evalRep{56.6} \\
    DeepSeek-V4.1-Flash-1214~\hfilll\citep{EvalDS1214} & \evalMoE{552B}{16B} & \evalSelf{69.8} & \evalSelf{85.4} & \evalSelf[\textbf]{71.9} & \evalSelf{78.8} & \evalSelf{46.2} & \evalRep[\textbf]{83.3} \\
    GLM-5.3-Flash~\hfilll\citep{GLM53Flash} & \evalMoE{320B}{18B} & \evalSelf{71.1} & \evalSelf[\underline]{87.5} & \evalSelf[\underline]{69.3} & \evalRep{84.7} & \evalSelf[\underline]{52.2} & \evalRep[\underline]{64.9} \\
    Kimi-K3~\hfilll\citep{KimiK3} & \evalMoE{2.8T}{104B} & \evalDash & \evalDash & \evalDash & \evalRep[\underline]{84.8} & \evalRep{55.9}\evalTwo & \evalRep{58.3}\evalTwo \\
    \scoreGroup{8}{Open-source specialists}
    Qwen-CUA~\hfilll\citep{Qwen-CUA} & \evalMoE{397B}{17B} & \evalRep{69.2} & \evalDash & \evalRep{50.4} & \evalRep[\textbf]{86.2} & \evalRep{48.4}\evalTwo & \evalDash \\
    CUA-Master~\hfilll\citep{EvalCUAMaster} & 27B (dense) & \evalRep{59.9}\evalHybrid & \evalDash & \evalRep{56.2} & \evalRep{80.2} & \evalRep{36.9}\evalTwo & \evalRep{36.3}\evalTwo \\
    Holo4-35B-A3B~\hfilll\citep{Holo4} & \evalMoE{35B}{3B} & \evalSelf{51.2} & \evalSelf{62.5} & \evalSelf{59.1} & \evalSelf{77.3} & \evalSelf{23.0} & \evalRep{30.1} \\
    \midrule
    \OurMethodBF{} & \evalMoE{35B}{3B} & {\textbf{\evalGuiMacAgentBench}} & {\textbf{\evalGuiMacArena}} & {\evalGuiWindowsAgentArena} & {\evalGuiOSWorldVerified} & {\textbf{\evalGuiOSWorldTwoOne}} & {\evalGuiOSWorldTwoOneWithCLI} \\
    \bottomrule
  \end{tabular*}
\end{table}

\paragraph{A common task interface.}
Two calls are enough to make any platform look the same to a worker.
The worker calls \texttt{setup\_task} before taking the first screenshot and \texttt{evaluate} before releasing the desktop, and the task adapter binds both calls to the same task specification described in Subsec.~\ref{subsec:data_task_construction}.
This keeps the judge's expectations consistent with the files and application state that the agent received.
In GUI-only runs, the policy receives the instruction and screen observations, while the state readers and reference solutions used to verify tasks remain outside its action space.

\paragraph{Executing a turn.}
Coordinates are resolved against the screen the policy just saw, not against a fixed resolution.
The harness extracts the ordered \texttt{computer\_use} calls from a response, ignores calls inside reasoning text, rescales normalized coordinates to the dimensions of the most recent screenshot, which can change when the observed window is resized, and resolves keyboard aliases for the target platform (App.~\ref{app:harness_grounding}).
The policy, not the harness, decides how much to do between observations.
In Fig.~\ref{fig:harness_example}, grouping a click, a text entry, and Enter saves two model round trips, but it also commits the edit before the agent can spot a misplaced click, so the agent ends its turn after opening \emph{Save As} to check which field has focus before typing.
Folding the context starts a new training block but does not reset the application, which keeps its open dialogs, cursor position, and unsaved edits.

\paragraph{Recording and scoring attempts.}
A record of what the model asked for is not a record of what the computer did, so we record the model response, the parsed calls, execution errors, and the resulting observation separately.
A wrong click followed by a valid screenshot lets the policy recover, whereas an attempt whose required screenshot remains unavailable after retries is excluded from online reinforcement learning.
The final verdict comes from the workspace, not from the agent's own report: a \texttt{terminate} call records the agent's assessment, but at termination or at the turn limit the evaluator inspects the workspace before the reset.
The last screen in Fig.~\ref{fig:harness_example}, for example, still asks for confirmation, so only the file check determines whether \texttt{April.xlsx} actually contains the edit and the original remains unchanged.
When the evaluator exposes individual checks, we retain their results alongside the task verdict: training can use partial credit from these checks and keeps a valid zero in the group, while evaluation follows the benchmark-specific scoring rules described in App.~\ref{app:eval_benchmarks}.
\section{Evaluation}
\label{sec:evaluation}

We evaluate a single \OurMethod policy on eight benchmarks, from individual document edits to desktop workflows spanning hundreds of turns.
The model activates 3B of its 35B parameters per output token, with reasoning enabled throughout.
In the GUI-only setting, the agent observes screenshots and acts through a mouse and keyboard.
On OSWorld~2.1, we also evaluate a Hybrid configuration that gives the agent shell access.

Fig.~\ref{fig:teaser} compares GUI-only performance across model sizes on six benchmarks.
Tab.~\ref{tab:eval_desktop} reports results on five desktop benchmarks, and Tab.~\ref{tab:eval_specialized} covers two office benchmarks and one computer-aided design (CAD) benchmark.
Both tables list total parameters and, for mixture-of-experts models, active parameters per output token.
DeepSeek activates 8B parameters during prefill and 16B during decoding.

We score each run on a 0--100 scale over tasks with valid grades, then average the run scores for each benchmark and mode.
The OSWorld~2.1 PG score awards partial credit for completed subgoals and weights each workflow equally.

All \OurMethod scores come from our own runs.
For each baseline and mode, we prioritize developer reports, followed by independent evaluations and then our own measurements (\evalSelfMark).
Outside OSWorld~2.0 and~2.1, we include a Hybrid score (\evalHybrid) only when the corresponding GUI-only score is unavailable.
We classify reports with unspecified tool access as Hybrid (App.~\ref{app:eval_sources}).

\begin{figure}[t]
  \centering
\includegraphics[trim=2pt 2pt 2pt 2pt]{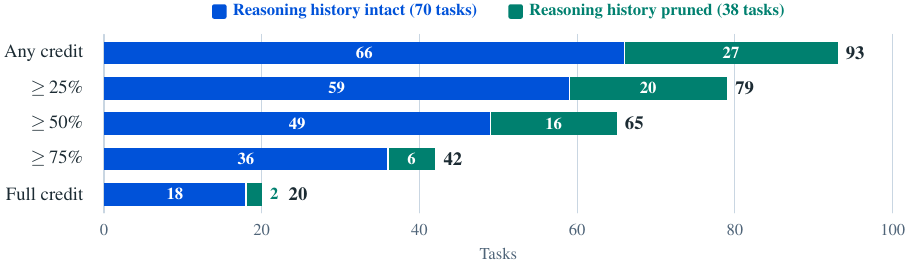}
  \caption{\textbf{Task progress on all 108 OSWorld~2.1 workflows under GUI-only control.}
  Each task counts toward every credit threshold it reaches.
  Colors indicate whether the harness pruned earlier reasoning during the trajectory.}
  \label{fig:eval_progress}
\end{figure}

\subsection{Desktop Control}
\label{subsec:eval_desktop}

\paragraph{Gains over the base model.}
On macOS, \OurMethod completes 507 of 676 task instances on MacAgentBench~\citep{MacAgentBench} and 43 of 48 tasks on MacArena~\citep{MacArena}.
Its pass rates of \evalGuiMacAgentBench\% and \evalGuiMacArena\% are the highest among the open-source models in Tab.~\ref{tab:eval_desktop}.
On Windows Agent Arena~\citep{bonatti2024j50}, the same policy completes \evalGuiWindowsAgentArena\% of tasks.
With the same 3B active parameters per token, \OurMethod outperforms Qwen4-35B-A3B by \emph{more than six percentage points on each of the three benchmarks}.

\begin{table}[t]
  \centering
  \caption{\textbf{Office and CAD scores} (0--100, $\uparrow$).
  We mark the \textbf{best} and \underline{second-best} open-source scores per row.
  Scores are GUI-only unless marked \evalHybrid{} (Hybrid).
  An asterisk (\evalSelfMark) marks scores we measured when no official result was available.}
  \label{tab:eval_specialized}
  \scoreTableStyle
  \renewcommand{\arraystretch}{1.15}
  \newcommand{\appGroup}[1]{{\footnotesize\figfont\bfseries\color{figMuted}#1}}
  \newcommand{\appModel}[3]{{\small\figfont\renewcommand{\arraystretch}{0.97}\begin{tabular}[b]{@{}c@{}}\textbf{#1}\\#2\\{\footnotesize\color{figMuted}#3}\end{tabular}}}
  \begin{tabular*}{\linewidth}{@{\extracolsep{\fill}}l*{9}{c}@{}}
    \toprule
    & \multicolumn{2}{c}{\appGroup{Closed-source models}} &
      \multicolumn{5}{c}{\appGroup{Open-source generalists}} &
      \multicolumn{2}{c@{}}{\appGroup{Open-source specialists}} \\
    \cmidrule(l{1pt}r{3pt}){2-3}\cmidrule(l{3pt}r{1pt}){4-8}\cmidrule(l{3pt}){9-10}
    {\small\figfont\renewcommand{\arraystretch}{0.97}\begin{tabular}[b]{@{}l@{}}\textbf{Benchmark}\\{\footnotesize\color{figMuted}Total/active}\end{tabular}} &
      \appModel{GPT-5.6}{Luna}{\evalUnknown} & \appModel{GPT-5.6}{Sol}{\evalUnknown} &
      \appModel{Qwen3.8}{Max}{2.4T/95B} & \appModel{Qwen4}{35B-A3B}{35B/3B} &
      \appModel{DeepSeek}{V4.1-Flash-1214}{552B/16B} & \appModel{GLM-5.3}{Flash}{320B/18B} &
      \appModel{Kimi}{K3}{2.8T/104B} & \appModel{Holo4}{35B-A3B}{35B/3B} & \appModel{Youtu}{VL-GUI}{35B/3B} \\
    \midrule
    OfficeBench & \evalRep{59.0}\evalHybrid & \evalRep{65.3}\evalHybrid & \evalRep{63.7}\evalHybrid & \evalSelf{58.0} & \evalSelf{46.0} & \evalSelf{50.0} & \evalRep[\underline]{65.3}\evalHybrid & \evalSelf{30.3} & {\textbf{\evalGuiOfficeBench}} \\
    WordEval & \evalDash & \evalRep{66.7}\evalHybrid & \evalDash & \evalSelf{63.4} & \evalSelf[\textbf]{81.3} & \evalSelf{66.0} & \evalRep{61.8}\evalHybrid & \evalSelf{45.2} & {\underline{\evalGuiWordEval}} \\
    CADWorld & \evalDash & \evalDash & \evalDash & \evalSelf{3.0} & \evalSelf{7.5} & \evalRep[\textbf]{12.5}\evalHybrid & \evalDash & \evalSelf{0.5} & {\underline{\evalGuiCADWorld}} \\
    \bottomrule
  \end{tabular*}
\end{table}

\paragraph{Long desktop workflows.}
On Ubuntu, \OurMethod scores \evalGuiOSWorldVerified{} on OSWorld-Verified~\citep{OSWorld-Verified}.
For the longer workflows in OSWorld~2.1~\citep{OSWorld21}, we compare GUI-only scores in Tab.~\ref{tab:eval_desktop}, excluding entries from version~2.0 (\evalTwo).
The agent earns nonzero credit on 93 of the 108 workflows and reaches at least half credit on 65, achieving a partial score of \evalGuiOSWorldTwoOne{} that \emph{ranks first among the open-source models in this comparison}.

\begin{table}[t]
  \centering
  \caption{\textbf{GUI-only interaction costs per task.}
  The last two rows count the trajectories that stop at each limit.}
  \label{tab:eval_cost}
  \reportTableStyle
  \begin{tabular*}{\linewidth}{@{\extracolsep{\fill}}lrrrr@{}}
    \toprule
    \multirow{2}{*}{\reportHead{Metric}} & \multicolumn{3}{c}{\reportHead{macOS and Windows}} &
    \reportHead{Ubuntu} \\
    \cmidrule(lr){2-4}\cmidrule(l){5-5}
    & \reportHead{MacAgentBench} & \reportHead{Windows Agent Arena} &
    \reportHead{MacArena} & \reportHead{OSWorld~2.1} \\
    \midrule
    Task instances & 676 & 154 & 48 & 108 \\
    Turn budget & 50 & 50 & 100 & 500 \\
    Mean attempted turns & 20 & 17 & 25 & 186 \\
    Median attempted turns & 14 & 12 & 18 & 148.5 \\
    90th percentile of turns & 47 & 36 & 55 & 392 \\
    \midrule
    Mean model calls & 21 & 18 & 26 & 190 \\
    Mean input tokens & 565,389 & 365,814 & 756,269 & 20,099,521 \\
    Mean output tokens & 9,888 & 12,076 & 11,423 & 230,340 \\
    Median output tokens & 3,475 & 2,808 & 3,992 & 109,782 \\
    \midrule
    Stopped at turn limit & 60 & 8 & 2 & 6 \\
    Stopped at context limit & 3 & 2 & 0 & 1 \\
    \bottomrule
  \end{tabular*}
\end{table}

\paragraph{GUI-only and Hybrid execution.}
We also evaluate \OurMethod on OSWorld~2.1 with a Hybrid harness that provides shell access alongside GUI actions (App.~\ref{app:eval_protocol}).
Using the GUI alone, \OurMethod (\evalGuiOSWorldTwoOne{}) already matches the Hybrid score of the Qwen4-35B-A3B base model (56.6) and exceeds the GUI-only scores of all other open models in Fig.~\ref{fig:intro_tool_gap}.
Adding shell access further raises \OurMethod to \evalGuiOSWorldTwoOneWithCLI{}, approaching the Hybrid performance of much larger open models such as Qwen3.8-Max (64.0) and GLM-5.3-Flash (64.9).

\subsection{Office Tasks and Computer-Aided Design}
\label{subsec:eval_specialized}

\paragraph{Office workflows and document editing.}
Using the GUI alone, \OurMethod completes 206 of 300 workflows (\evalGuiOfficeBench\%) on OfficeBench~\citep{OfficeBench} and 458 of 642 document edits (\evalGuiWordEval\%) on WordEval~\citep{EvalWordEval}.
Among the open-source models in Tab.~\ref{tab:eval_specialized}, \OurMethod \emph{ranks first on OfficeBench and second on WordEval} when we include both GUI-only and Hybrid results.

\paragraph{Computer-aided design.}
CADWorld~\citep{CADWorld} evaluates the FreeCAD projects that agents save.
At \evalGuiCADWorld{} points, \OurMethod has the highest GUI-only score on CADWorld among the models in Tab.~\ref{tab:eval_specialized}.
Only GLM-5.3-Flash scores higher, with 12.5 points in Hybrid mode.

\subsection{History Pruning on Long Workflows}
\label{subsec:eval_context}

We analyze the same 108 GUI-only trajectories used to compute the OSWorld~2.1 score in Tab.~\ref{tab:eval_desktop}.
When the input reaches 200K tokens, the harness removes earlier reasoning while retaining instructions and actions.

\paragraph{Progress with pruned history.}
As Fig.~\ref{fig:eval_progress} shows, the harness prunes earlier reasoning at least once on 38 workflows.
The agent earns credit on 27 of these workflows and at least half credit on 16, including two full solutions.
Across the full OSWorld~2.1 run, the 90th percentile of trajectory length in Tab.~\ref{tab:eval_cost} reaches 392 turns.
With pruning enabled, \emph{107 of 108 trajectories stay within the context budget}.

\subsection{Trajectory Length and Token Usage}
\label{subsec:eval_cost}

Tab.~\ref{tab:eval_cost} covers all 986 GUI-only trajectories across four benchmarks.
The macOS and Windows runs use a fixed 128K-token window.
On OSWorld~2.1, we use the same history pruning policy as in Subsec.~\ref{subsec:eval_context}.
We sum token usage across all recorded calls per task, including repeated input history, retries, and confirmations (App.~\ref{app:eval_tasks}).

\paragraph{Interaction length.}
On OSWorld~2.1, the median trajectory spans 148.5 turns, exceeding the full turn budget of each of the other three benchmarks.
The same policy takes a median of 14 turns on MacAgentBench, 18 on MacArena, and 12 on Windows Agent Arena.

\paragraph{Token usage.}
Median output ranges from 2{,}808 to 3{,}992 tokens per task on macOS and Windows, compared with 109{,}782 on OSWorld~2.1.
On both macOS benchmarks, \OurMethod achieves the highest open-source pass rate in Tab.~\ref{tab:eval_desktop} with \emph{median costs below 20 turns and 4{,}000 output tokens per task}.
\section{Related Work}
\label{sec:related_work}

\subsection{GUI and Hybrid Computer-Use Agents}
\label{subsec:rw_gui_hybrid_cua}

Beyond the CLI and hybrid designs introduced in Sec.~\ref{sec:introduction}~\citep{bechard2026i24,CLI-Anything,CoAct-1,AgentS3,HybridCUA,QwenUIAgent,OpenGCUA}, some systems replace pixels and clicks altogether with structured state and semantic actions~\citep{ASIL}.
Each family is bounded differently: tool-mediated agents are limited by the interfaces an application chooses to expose, whereas screen-only agents are limited by long-horizon visual execution.

Within the GUI route, research has evolved from modular screen parsers and scaffolds~\citep{OmniParser,AgentS} alongside dedicated coordinate grounding models~\citep{SeeClick,OS-ATLAS,Aguvis,xie2025w41} to unified end-to-end policies.
Several proprietary agents control browsers and desktops from pixels~\citep{anthropic2024computeruse,openai2025cua,google2025geminicua}.
Skydive~\citep{openai2026skydive} uses live desktop video and voice for real-time interaction.
Open native models have scaled from early foundations~\citep{UI-TARS,OpenCUA,ScaleCUA} to multi-device families~\citep{Mobile-Agent-v3,MAI-UI,UIVenus2,MolmoWeb2}.
The closest systems to \OurMethod are UI-TARS-2~\citep{UI-TARS-2}, Qwen-UI-Agent~\citep{QwenUIAgent}, and Qwen-CUA~\citep{Qwen-CUA}.

\subsection{Training Computer-Use Agents}
\label{subsec:rw_cua_training}

SFT teaches grounding and planning from demonstrations, synthetic tasks, and reasoning traces~\citep{OpenCUA,ScaleCUA,xie2025w41}.
These recipes supervise demonstrations uniformly, whereas we select the turns that are worth imitating and enter RL from an interpolation of the fine-tuned and base weights~\citep{wortsman2022robust} rather than from the fine-tuned checkpoint itself.

Early online RL introduces environment rollouts and evolving curricula~\citep{DigiRL,WebRL}, while methods based on Group Relative Policy Optimization (GRPO)~\citep{shao2024deepseekmath} improve grounding and replay~\citep{UI-R1,GUI-R1,ARPO}.
Multi-turn desktop RL adds alternating supervised and reinforcement schedules~\citep{ComputerRL,EvoCUA-1.5,MolmoWeb2}, visual folding~\citep{Qwen-CUA}, and process or proactive verification~\citep{PRO-CUA,VeriCUA}.
Unlike learned process rewards, which can invite reward hacking without executable checks~\citep{EvoCUA-1.5}, our turn-level credit stays anchored to verified task outcomes.

\subsection{Computer-Use Environments and Evaluation}
\label{subsec:rw_cua_eval}
Computer-use evaluation has progressed from offline web traces and static grounding~\citep{Mind2Web,ScreenSpot-Pro,xie2025w41} to executable sandboxes across web, mobile, and desktop operating systems~\citep{WebArena,AndroidWorld,OSWorld,bonatti2024j50}.
As agents improve on standard suites, newer benchmarks have shifted toward higher realism and finer diagnostics, including live web tasks~\citep{xue2025e44}, cross-platform efficiency~\citep{MMBench-GUI}, multi-hour workflows~\citep{OSWorld20}, procedural subgoal checks~\citep{OSWorld-Pro}, and full-duplex interaction~\citep{DuplexGUI}.
Beyond benchmarking, scaling online reinforcement learning requires large pools of resettable, deterministic environments, driving automated task-and-verifier synthesis~\citep{CUAGym}, unified multi-platform gyms~\citep{MAI-Gym,CUA-Lite}, and copy-on-write desktop forking~\citep{TClone}.
Standardized speed tests~\citep{Cua-Speedrun} and studies of the limits of harness improvements~\citep{tian2026e4} motivate evaluating model behavior and execution latency together.
Unlike releases that target a single component of this stack, we share one execution harness across data collection, online training, and evaluation.
\section{Conclusion and Outlook}
\label{sec:conclusion}

\paragraph{Conclusion.}
We present \OurMethod, an open agent that operates desktop applications through screenshots, a mouse, and a keyboard.
Data collection, online training, and evaluation share one action format, one screenshot-folding rule, and one execution loop.
During SFT, we supervise selected actions and corrections in contexts of up to 256K tokens.
We then merge the fine-tuned weights with the base weights to recover general reasoning skills.
RL starts from this merged policy and refines it on live desktops using verified outcomes, turn-level penalties, and structured credit assignment.
Our evaluation shows that a compact agent can deliver competitive GUI-only performance across all three desktop platforms, leading the open-source models in our comparison on both macOS benchmarks.
On long-horizon workflows, however, the agent often completes a large share of intermediate subgoals without finishing the entire task, so turning partial progress into full completion remains a challenge.

\paragraph{Outlook.}
Several directions follow directly from our design.
(i) Responsiveness in our \emph{discrete screenshot--action loop} depends on inference latency at each turn.
The next step toward real-time collaboration is to support continuous video and voice streaming and let the user interrupt a task as in closed real-time systems.
(ii) Folding older screenshots keeps long episodes within context limits but restricts how much visual detail the agent can revisit.
Online reinforcement learning is also limited to tasks whose outcomes can be checked programmatically.

\section*{Contributions}
\label{sec:contributions}
We would like to express our sincere gratitude to all contributors, including those not listed in the paper, for
their invaluable support and efforts. The contributors within each group are listed in no particular order.

\paragraph{Core Contributors}
Zhixiang~Wei\hfill
Yongxiang~Hua\hfill
Yunhang~Shen\hfill
Zhangquan~Chen\hfill
Mingkong~Tang\\[2pt]
Haodong~Lin\hfill
Zewen~Ding\hfill
Zhouyang~Jiang\hfill
Kai~Wang\hfill
Deqiang~Jiang\hfill
Yinsong~Liu\hfill
Xin~Li\textsuperscript{\rm \#}\hfill
Haoyu~Cao\textsuperscript{\rm *}
\paragraph{Contributors}
Zhengye~Zhang\hfill
Shizhuo~Hou\hfill
Cankun~Guo\hfill
Jinliang~Zeng\hfill
Hongze~Shen\hfill
Xinghua~Jiang\\[2pt]
Shuangyin~Liu\hfill
Kun~Yin\hfill
Ke~Li\hfill
Di~Yin\hfill
Qianyu~Li\hfill
Zhongpeng~Cai\hfill
Bing~Liu\hfill
Yunfei~Wu\hfill
Xiaotian~Li\\[2pt]
Yanqiu~Qu\hfill
Peng~Li\hfill
Yi~Zhang\hfill
Zhaoxu~Zhong\hfill
Shunxing~Zhong\hfill
Kaijing~Chen\hfill
Huijun~Cheng
\par\medskip
\textsuperscript{\rm \#}Project lead\quad
\textsuperscript{\rm *}Corresponding author

\clearpage

\setcitestyle{numbers,square}

\clearpage
\appendix

\section*{Appendix}
\addcontentsline{toc}{section}{Appendix}

\section{Data Construction Details}
\label{app:data_details}
\subsection{Judge Validation}
\label{app:data_judge}

We evaluate the judge twice on the initial state and twice on the reference solution; it must reject the former and accept the latter on both runs.
We then perturb one property of the reference solution at a time and require the judge to reject each perturbed state.
We also rerun setup on a solved desktop to confirm that it restores the initial conditions, and we log setup and judging errors separately from agent failures.

\subsection{Outcome Verification Record}
\label{app:data_verification}

To keep the agent's own assessment from influencing the verdict, a text-only model reads the reasoning at each step and describes the immediate goal in at most 15 words.
A rule-based filter then removes any remaining claims of success, failure, or correctness from these descriptions.
We retain all screenshots when a trajectory has 16 or fewer.
For longer sequences we keep the first screenshot, ten evenly spaced screenshots from the middle, and the last five.

\section{Training Details}
\label{app:sft_details}

\subsection{Supervised Fine-Tuning Objective}
\label{app:sft_loss}

Let $\mathcal{S}$ denote the set of supervised token positions $(b,u)$ in a batch, where $b$ indexes training samples and $u$ indexes token positions within each sample.
Given the multimodal prefix $x_{b,<u}$, the policy $\pi_\theta$ predicts token $x_{b,u}$.
We minimize the weighted negative log-likelihood, normalized by the total number of supervised tokens $|\mathcal{S}|$,
\begin{equation}
  \mathcal{L}_{\mathrm{SFT}}(\theta)
  = -\frac{1}{|\mathcal{S}|}
    \sum_{(b,u)\in\mathcal{S}} w_{bu}
    \log \pi_\theta(x_{b,u}\mid x_{b,<u}),
  \qquad
  w_{bu} =
  \begin{cases}
    0.2 & \text{for reasoning text},\\
    1   & \text{for other supervised tokens}.
  \end{cases}
  \label{eq:sft_loss}
\end{equation}

\subsection{Supervised Fine-Tuning Optimization}
\label{app:sft_optimization}

We use Adam~\citep{kingma2015adam} with $(\beta_1,\beta_2)=(0.9,0.95)$.
Each stage runs for two epochs, after which we discard any remaining samples that do not form a full batch.
Both stages use cosine learning-rate decay, and the short-context stage begins with five linear warmup steps.
At the transition to long-context training, we carry over the model weights and learning rate, reset the optimizer state, and continue training without additional warmup.

\section{Environments and Harness Details}
\label{app:harness_details}

\subsection{Action Grounding}
\label{app:harness_grounding}

The executor uses the dimensions $W\times H$ of the most recent screenshot and maps coordinates $(u,v)\in[0,1000]^2$ to pixels by
\begin{equation}
  (x,y) =
  \left(\operatorname{round}\!\left(\frac{u(W-1)}{1000}\right),
        \operatorname{round}\!\left(\frac{v(H-1)}{1000}\right)\right).
  \label{eq:harness_grounding}
\end{equation}
It applies the same mapping to both endpoints of a drag.

\section{Evaluation Protocol}
\label{app:eval_protocol}

\subsection{Benchmark Coverage and Scoring}
\label{app:eval_benchmarks}

We fix each task list in advance and retry infrastructure failures.
We retain valid zero scores and exclude tasks with missing grades.
For partial credit, we average unrounded task scores and multiply by 100.

\paragraph{macOS and Windows.}
MacAgentBench~\citep{MacAgentBench} lists 676 task instances with 169 distinct task IDs.
We score every instance separately, including repeated IDs.
We use 48 native MacArena tasks~\citep{MacArena} and 154 Windows Agent Arena tasks~\citep{bonatti2024j50}.
On Windows, a task succeeds if its score rounded to two decimals is at least 0.90.

\paragraph{Ubuntu.}
For OSWorld-Verified~\citep{OSWorld,OSWorld-Verified}, we exclude tasks requiring Google Drive authorization and average the valid grades, including zeros.
We evaluate \OurMethod on all 108 OSWorld~2.1 tasks~\citep{OSWorld21} in both GUI-only and Hybrid modes, including tasks that require simulated user interaction, GitLab, or multiple phases.
For each mode, we give all 108 tasks equal weight when averaging partial credit.
In Hybrid mode, a command-line harness provides shell access alongside GUI actions.

\paragraph{Application benchmarks.}
We measure task success on all 300 OfficeBench workflows~\citep{OfficeBench}.
For WordEval~\citep{EvalWordEval}, we use the case-weighted pass rate over all 642 editing tasks.
For CADWorld~\citep{CADWorld}, we use the overall score from the extended evaluation of saved FreeCAD projects~\citep{EvalCADWorld}.

\subsection{Model and Execution Settings}
\label{app:eval_execution}

\paragraph{Qwen4-35B-A3B.}
We enable reasoning and use structured computer actions.

\paragraph{Holo4-35B-A3B.}
In our own runs, we use only GUI actions.

\paragraph{GUI actions and step budgets.}
For \OurMethod, we enable reasoning.
We allow 50 steps each on MacAgentBench and Windows Agent Arena, 100 on MacArena, 200 on OSWorld-Verified, and 500 on OSWorld~2.1.
Prompts and budgets can vary across baselines.

\paragraph{History pruning on OSWorld.}
In the main GUI-only OSWorld evaluations, we prune earlier reasoning at 200K input tokens while retaining instructions and actions.

\subsection{Trajectory Metrics}
\label{app:eval_tasks}

\paragraph{Trajectory selection.}
For OSWorld~2.1, Fig.~\ref{fig:eval_progress} and Tab.~\ref{tab:eval_cost} use the same 108 GUI-only trajectories as Tab.~\ref{tab:eval_desktop}, one per task.
We group trajectories by whether the harness prunes earlier reasoning at least once.
The MacAgentBench, Windows Agent Arena, and MacArena cost measurements use a fixed 128K-token window.

\paragraph{Stopping conditions.}
We count every attempted turn, including a final request that reaches the context or time limit.
The 90th percentile is the length at rank $\lceil 0.9n\rceil$ in ascending order.
We use the recorded stopping reason independently of the task grade.
For example, ten MacAgentBench tasks pass after exhausting the turn budget.

\paragraph{Token accounting.}
We sum the token counts of all model responses for each task, including repeated input history, retries, and confirmations.
We exclude resets, grading calls, and unanswered requests.
For OSWorld~2.1, we count 20,490 responses with usage records and exclude four empty replies without token counts.

\paragraph{Generation settings.}
We use a temperature of 0.7 and a default limit of 16,384 output tokens per call.

\subsection{Sources of Baseline Scores}
\label{app:eval_sources}

For each baseline we prefer an official score from the model developer for the same benchmark and interaction mode, fall back to a published independent evaluation, and otherwise evaluate the baseline ourselves.
Outside OSWorld~2.0 and~2.1, we use a published Hybrid score only if no GUI-only result is available.
We classify reports with unspecified tool access as Hybrid.
The model citations in Tab.~\ref{tab:eval_desktop} also apply to Tab.~\ref{tab:eval_specialized}.
Tab.~\ref{tab:eval_sources} gives the source of each baseline score.
An asterisk (\evalSelfMark) marks a baseline score we measured, and a dash indicates that we report no score.
Outside the dedicated OSWorld Hybrid column, \evalHybrid{} marks Hybrid scores.
The OSWorld GUI-only and Hybrid columns use version~2.1 unless marked \textsuperscript{\ensuremath{\dagger}} (version~2.0).

\begin{table}[t]
  \centering
  \caption{\textbf{Sources of the baseline scores} in Tab.~\ref{tab:eval_desktop} and Tab.~\ref{tab:eval_specialized}.
  Each citation identifies the source of a reported score. An asterisk (\(\ast\)) marks our own evaluation, a dagger (\(\dagger\)) denotes OSWorld~2.0, and a dash indicates that we report no score.}
  \label{tab:eval_sources}
  \newcommand{\srcHead}[1]{{\figfont\footnotesize\bfseries\shortstack{#1}}}
  \newcommand{\srcOwn}{\textcolor{figBlue}{\ensuremath{\ast}}}
  \newcommand{\srcTwo}{\rlap{\textsuperscript{\ensuremath{\dagger}}}}
  \newcommand{\srcDash}{\textcolor{figMuted!62}{\textendash}}
  \setlength{\tabcolsep}{0pt}
  \setlength{\aboverulesep}{1.5pt}
  \setlength{\belowrulesep}{1.5pt}
  \renewcommand{\arraystretch}{1.10}
  \figfont\small
  \begin{tabular*}{\linewidth}{@{\extracolsep{\fill}}l*{9}{c}@{}}
    \toprule
    \multirow{3}{*}{\reportHead{Model}} &
    \multicolumn{6}{c}{\reportHead{Desktop control (Tab.~\ref{tab:eval_desktop})}} &
    \multicolumn{3}{c}{\reportHead{Office and CAD (Tab.~\ref{tab:eval_specialized})}} \\
    \cmidrule(lr){2-7}\cmidrule(l){8-10}
    & \multirow{2}{*}{\srcHead{MacAgent\\Bench}} & \multirow{2}{*}{\srcHead{Mac\\Arena}} &
    \multirow{2}{*}{\srcHead{Windows\\Agent Arena}} &
    \multicolumn{3}{c}{\srcHead{OSWorld}} &
    \multirow{2}{*}{\srcHead{OfficeBench}} & \multirow{2}{*}{\srcHead{WordEval}} &
    \multirow{2}{*}{\srcHead{CADWorld}} \\
    \cmidrule(lr){5-7}
    & & & & \srcHead{Verified} & \srcHead{GUI-only} & \srcHead{Hybrid} & & & \\
    \midrule
    Claude Sonnet 5 & \srcDash & \srcDash & \srcDash & \citep{EvalSonnet5Card} & \citep{EvalSonnet55Card} & \srcDash & \srcDash & \srcDash & \srcDash \\
    Claude Sonnet 5.5 & \srcDash & \srcDash & \srcDash & \srcDash & \citep{EvalSonnet55Card} & \srcDash & \srcDash & \srcDash & \srcDash \\
    GPT-5.6 Luna & \srcDash & \srcDash & \srcDash & \citep{EvalCUAMaster} & \citep{EvalCUAMaster}\srcTwo & \citep{EvalGPT56}\srcTwo & \citep{EvalVixcessOffice} & \srcDash & \srcDash \\
    GPT-5.6 Sol & \srcDash & \srcDash & \citep{CUA-Lite} & \citep{EvalCUAMaster} & \citep{EvalCUAMaster}\srcTwo & \citep{EvalSage} & \citep{EvalJITAgent} & \citep{EvalWordEval} & \srcDash \\
    GPT-6.1 Terra (Max) & \srcDash & \srcDash & \srcDash & \srcDash & \srcDash & \citep{GPT61Terra} & \srcDash & \srcDash & \srcDash \\
    GPT-6.2 Sol & \srcDash & \srcDash & \srcDash & \srcDash & \citep{EvalAnthropic56} & \citep{EvalDS1214} & \srcDash & \srcDash & \srcDash \\
    \midrule
    Qwen3.8-Max & \citep{MAI-Gym} & \srcDash & \srcDash & \citep{EvalCUAMaster} & \citep{OpenGCUA} & \citep{OpenGCUA} & \citep{EvalSEPM} & \srcDash & \srcDash \\
    Qwen4-35B-A3B & \srcOwn & \srcOwn & \srcOwn & \srcOwn & \srcOwn & \citep{EvalOpenCode} & \srcOwn & \srcOwn & \srcOwn \\
    DeepSeek-V4.1-Flash-1214 & \srcOwn & \srcOwn & \srcOwn & \srcOwn & \srcOwn & \citep{EvalDS1214} & \srcOwn & \srcOwn & \srcOwn \\
    GLM-5.3-Flash & \srcOwn & \srcOwn & \srcOwn & \citep{EvalGLMVerified} & \srcOwn & \citep{OpenGCUA} & \srcOwn & \srcOwn & \citep{EvalCADWorld} \\
    Kimi-K3 & \srcDash & \srcDash & \srcDash & \citep{KimiK3} & \citep{EvalCUAMaster}\srcTwo & \citep{KimiK3}\srcTwo & \citep{EvalSEPM} & \citep{EvalWordEval} & \srcDash \\
    \midrule
    Qwen-CUA & \citep{Qwen-CUA} & \srcDash & \citep{EvalCUAMaster} & \citep{Qwen-CUA} & \citep{Qwen-CUA}\srcTwo & \srcDash & \srcDash & \srcDash & \srcDash \\
    CUA-Master & \citep{EvalCUAMaster} & \srcDash & \citep{EvalCUAMaster} & \citep{EvalCUAMaster} & \citep{EvalCUAMaster}\srcTwo & \citep{EvalCUAMaster}\srcTwo & \srcDash & \srcDash & \srcDash \\
    Holo4-35B-A3B & \srcOwn & \srcOwn & \srcOwn & \srcOwn & \srcOwn & \citep{EvalHoloTraj} & \srcOwn & \srcOwn & \srcOwn \\
    \bottomrule
  \end{tabular*}
\end{table}

\paragraph{Baselines in Fig.~\ref{fig:teaser}.}
We evaluate Qwen4-35B-A3B, DeepSeek-V4.1-Flash-1214, GLM-5.3-Flash, and Holo4-35B-A3B on all six benchmarks.
OpenGCUA reports Qwen3.8-Max on OSWorld~2.1~\citep[Table~2]{OpenGCUA}.
Qwen-CUA reports its own MacAgentBench and OSWorld~2.0 scores~\citep[Table~1]{Qwen-CUA}.
CUA-Master reports its own results alongside those of Qwen-CUA on Windows Agent Arena and Kimi-K3 on OSWorld~2.0~\citep[Tables~1 and~2]{EvalCUAMaster}.

\filbreak

\paragraph{OSWorld-Verified.}
Anthropic allows Sonnet~5 up to 100 steps.
Qwen-CUA earns 310.2 credits across 360 tasks, including one incomplete record.
The GLM-5.3-Flash evaluation covers 360 tasks after one grading error.
HybridCUA identifies Kimi-K3's score as GUI-only~\citep[Fig.~2]{HybridCUA}.

\paragraph{OSWorld versions and task sets.}
The two Kimi-K3 entries marked \textsuperscript{\ensuremath{\dagger}} use version~2.0.
CUA-Master reports the GUI-only score.
We list the Kimi team's score under Hybrid because the report does not specify tool access.
OpenGCUA separately evaluates Kimi-K3 on the 82 offline tasks in version~2.1~\citep[Table~2]{OpenGCUA}.
Anthropic uses this split for GPT-6.2 Sol.
For Sonnet~5 and~5.5, it averages five attempts per task on all 108 tasks with a 500-step limit.
OpenAI reports GPT-6.1 Terra at maximum effort on the offline split, and DeepSeek reports DeepSeek-V4.1-Flash-1214 and GPT-6.2 Sol on the same split.
Neither report specifies tool access.

\paragraph{Hybrid runs.}
CUA-Master reports its version~2.0 Hybrid score separately~\citep[Fig.~6]{EvalCUAMaster}.
Sage tests GPT-5.6 Sol with Codex.
Qwen4-35B-A3B uses OpenCode with shell and internet access and a 300-step limit on all 108 tasks.
H~Company averages 98 of 106 Holo4-35B-A3B runs on version~2.1, excluding eight that used prohibited methods.

\paragraph{Office and CAD tasks.}
On OfficeBench, Vixcess tests GPT-5.6 Luna at maximum effort with shell access on 300 tasks.
JIT-Agent reports GPT-5.6 Sol~\citep[Table~2]{EvalJITAgent}.
SEPM tests Qwen3.8-Max and Kimi-K3 on 300 tasks with a fixed planner and judge.
For WordEval, we use the \emph{Overall Case} pass rates for Codex and Kimi Code~\citep[Table~3]{EvalWordEval}.
The Hybrid score for GLM-5.3-Flash on CADWorld comes from the extended evaluation~\citep{EvalCADWorld}.

\filbreak
\section{Reinforcement Learning Details}
\label{app:rl_details}

\subsection{Task Sampling by Reward Disagreement}
\label{app:rl_sampling}

Disagreement among rollouts changes over training: a task too hard to yield any progress early on may be consistently solved later.
Our optional sampler therefore estimates how often recent groups on a task obtained at least two distinct valid scores, discounts older observations, and reduces the sampling probability of tasks that repeatedly yield ties.
A minimum sampling probability and a cap on consecutive skips let the model revisit tasks as its capabilities change.
Even if every rollout fails, a task can remain informative when some rollouts satisfy more requirements than others.

\subsection{Why Binary Rewards Collapse on Long Tasks}
\label{app:rl_density}

For $K$ independent rollouts with the same success probability $p$, a binary reward separates rollouts with probability $1-p^K-(1-p)^K$.
When a long sequence of required decisions makes complete success rare, $p$ approaches zero and most groups tie at zero, leaving every rollout with zero task advantage in Eq.~\ref{eq:rl_task_advantage}.

\subsection{Prefix-Tree Construction}
\label{app:rl_tree_build}

We build the structure offline from earlier policy rollouts.
For each covered task, an offline agent recursively splits eight prior rollouts into segments by intent.
It links each atomic goal to the relevant actions, checking screenshots when their effects are ambiguous.
It aligns equivalent goals, retains distinct methods, and flags rare ones.
It compares successful and failed paths to find their shared prefix and the first consequential divergence.
For each method, we then count the distinct rollouts that used it and the number that ultimately succeeded.

\subsection{From Turn Credit to a Policy Update}
\label{app:rl_credit}

\begin{table}[t]
  \centering
  \caption{\textbf{Long-context RL settings for the reward-density comparison.}
  This run supplies the 8,390 rollout groups of eight attempts compared in Subsec.~\ref{subsec:rl_rewards}.}
  \label{tab:rl_long_context}
  \reportTableStyle
  \begin{tabular*}{\linewidth}{@{\extracolsep{\fill}}lclc@{}}
    \toprule
    \reportHead{Interaction setting} & \reportHead{Value} &
    \reportHead{Optimization setting} & \reportHead{Value} \\
    \midrule
    Attempts per draw & 8 & Blocks per batch & 5,200 \\
    Sampling temperature & 0.7 & Optimizer steps per batch & 1 \\
    Screenshots retained per fold & 10 & Constant learning rate & $10^{-6}$ \\
    Tokens per block (max.) & 131,072 & Reasoning weight $\lambda_{\mathrm{think}}$ & 0.2 \\
    Tokens per response (max.) & 16,384 & IcePop cutoff $q_{\max}$ & 2.0 \\
    Length penalty range (tokens) & 2,048--8,192 & Reference KL coefficient & 0 \\
    \bottomrule
  \end{tabular*}
\end{table}

\paragraph{Assigning credit to response tokens.}
One rollout can span several training blocks, and a block can contain several turns.
Let $\mathcal U$ be the set of supervised response tokens in a batch.
When an earlier response reappears as context after a fold, we mask it from the loss so that each token enters $\mathcal U$ only once.
For token $k=(i,t,u)$ at position $u$ of turn $t$ in rollout $i$, we combine the group-relative advantage $A_i$ from Eq.~\ref{eq:rl_task_advantage} with the turn correction $c_{it}$ from Eq.~\ref{eq:rl_tree_credit} and a local penalty $p_{it}\leq 0$,
\begin{equation}
  \widehat A_k=w_k A_i+c_{it}+p_{it},
  \qquad
  w_k=\begin{cases}
    \lambda_{\mathrm{think}} & \text{for reasoning tokens},\\
    1 & \text{for other response tokens}.
  \end{cases}
  \label{eq:rl_turn_advantage}
\end{equation}
The reasoning weight scales only $A_i$.
We apply penalties for format violations, repetition, or excessive length only to the affected turn.
If we discard a response at the output limit and resample it without executing an action, the discarded tokens receive only $p_{it}$.

The tree correction can change the sign of the advantage within a block.
In the failed rollout in Fig.~\ref{fig:rl_prefix_tree}, both the edit and the overwrite start with $A_i=-1$.
With tree credit and no local penalties, the action tokens for the edit receive $+1$ and those for the overwrite receive $-3$.
The long-context run used for the reward-density comparison (Tab.~\ref{tab:rl_long_context}) sets $c_{it}=0$.

\paragraph{Correcting for policy lag.}
Fig.~\ref{fig:rl_async}(b) shows how a single rollout can span two policy versions.
For each token $x_k$, we record its log probability $\ell_k^{\mathrm{beh}}$ under the policy that sampled it.
The learner scores $x_k$ on its original multimodal prefix $h_k$ and replays the recorded expert routing decisions.
With learner parameters $\theta_0$ before the update, the IcePop weight~\citep{zhao2025icepop} for token $k$ is
\begin{equation}
  \ell_k(\theta)=\log\pi_\theta(x_k\mid h_k),
  \qquad
  q_k=\exp\!\bigl(\ell_k(\theta_0)-\ell_k^{\mathrm{beh}}\bigr),
  \qquad
  \rho_k=q_k\,\mathbf{1}\{q_k\leq q_{\max}\}.
  \label{eq:rl_lag_correction}
\end{equation}
When $q_k>q_{\max}$, the token contributes no direct gradient but remains in the context for later predictions.

\paragraph{Policy update.}
For the run in Tab.~\ref{tab:rl_long_context}, the learner takes one optimizer step per batch of 5,200 blocks.
We hold $\rho_k$ and $\widehat A_k$ fixed during backpropagation.
The policy gradient for this step, written in the ascent direction, is
\begin{equation}
  \widehat g
  =\frac{1}{|\mathcal U|}\sum_{k\in\mathcal U}
    \rho_k\,\widehat A_k\,
    \left.\nabla_\theta \ell_k(\theta)\right|_{\theta=\theta_0}.
  \label{eq:rl_policy}
\end{equation}
The denominator counts supervised tokens before the IcePop cutoff.
We use a detached copy of $\ell_k(\theta_0)$ from the same forward pass as the pre-update reference.
Since we evaluate the gradient only at $\theta_0$, the probability ratio to this reference equals one and policy-ratio clipping leaves Eq.~\ref{eq:rl_policy} unchanged.
The IcePop ratio $q_k$ in Eq.~\ref{eq:rl_lag_correction} can still differ from one because it compares the learner with the sampling policy.

\subsection{Analysis Protocol}
\label{app:rl_analysis}

\paragraph{Reward density.}
We report reward density only on groups whose eight attempts are all complete and comparable.
Of 32,557 draws, 15,181 have eight distinct recorded attempts.
We exclude 294 groups with invalid or missing scores, 23 without valid lengths, and 6,474 with unfinished attempts.
We compute the variance of the eight rule scores before penalties in each retained group, then average over the 8,390 groups.

\paragraph{Turn credit.}
Annotation agents inspect each group and its evaluator.
We review the labels and exclude three rollouts with disputed verdicts.
The example is the group's shortest other successful rollout.
The criteria specify goals and completion tests.
We score $A_i+c_{it}$ before token weighting and penalties.
Cosine compares pooled credits with reference values over 6,020 turns.
On the 4,976 turns with nonzero reference credit, \emph{wrong-sign mass} is the share of absolute credit on turns where the assigned and reference signs disagree.
For 138 failures with a localizable error (excluding loops and environment failures), \emph{negative credit on correct turns} is the share of total negative credit assigned to routine progress or decisive correct choices.
Hit@1 averages 400 random tiebreaks among the lowest-credit turns per failure.

\end{document}